\RequirePackage{fix-cm}
\documentclass[10pt,twocolumn,letterpaper]{article}

\usepackage[pagenumbers]{cvpr} 

\usepackage{array,multirow,colortbl,placeins}
\usepackage{algorithm}
\usepackage{algpseudocode}
\newcolumntype{C}[1]{>{\centering\arraybackslash}m{#1}}
\definecolor{resultfirst}{HTML}{FF0000}
\definecolor{resultsecond}{HTML}{0000FF}
\newcommand{\bestresult}[1]{\textcolor{resultfirst}{\textbf{#1}}}
\newcommand{\secondresult}[1]{\textcolor{resultsecond}{\underline{#1}}}
\newcommand{\resultblank}{\phantom{00.000}}
\newcommand{\resultvalue}[1]{\if\relax\detokenize{#1}\relax\resultblank\else#1\fi}
\newcommand{\effparts}[3]{\resultvalue{#1}\,(\resultvalue{#2}\,+\,\resultvalue{#3})}
\newcommand{\stepparts}[2]{\resultvalue{#1}\,+\,\resultvalue{#2}}

\usepackage{xcolor}
\definecolor{GaColor}{HTML}{0F766E}
\definecolor{MColor}{HTML}{203B65}
\definecolor{EnhancerColor}{HTML}{4F46A5}

\definecolor{cvprblue}{rgb}{0.21,0.49,0.74}
\usepackage[pagebackref,breaklinks,colorlinks,allcolors=cvprblue]{hyperref}
\usepackage{twemojis}

\def\confName{CVPR}
\def\confYear{2027}

\title{%
  \texorpdfstring{%
    \raisebox{-0.15em}{\twemoji[height=1.1em]{1f3ae}}%
    \hspace{0.2em}%
    \textcolor{GaColor}{Ga}%
    \textcolor{MColor}{M}%
    \textcolor{EnhancerColor}{Enhancer}:
    Efficient Diffusion-Based Continuous Space-Time
    Video Super-Resolution with Content-Adaptive
    \textcolor{GaColor}{Ga}ussian
    \textcolor{MColor}{M}odeling
  }{%
    GaMEnhancer: Efficient Diffusion-Based Continuous Space-Time
    Video Super-Resolution with Content-Adaptive Gaussian Modeling
  }%
}
\author{
    Shuoyan Wei$^{1,2,5}$\ \ \ 
    Feng Li$^{3}$\ \ \ \ 
    Man Liu$^{4}$\ \ \ \ 
    Zeyu Xiao$^{5}$\ \ \ 
    Huihui Bai$^{1,2}$\footnotemark[2]\ \ \ 
    Xinchao Wang$^{5}$\ \ \ \\
    $^{1}$Institute of Information Science, Beijing  Jiaotong University\\
    $^{2}$Visual Intelligence + X International Cooperation Joint Laboratory of the Ministry of Education\\
    $^{3}$Hefei University of Technology \ \ \ 
    $^{4}$Anhui University \ \ \ 
    $^{5}$National University of Singapore\\
{ \url{https://w-shuoyan.github.io/GaMEnhancer/}}
}

\usepackage{etoolbox}

\makeatletter
\patchcmd{\@maketitle}
    {\vspace*{12pt}}
    {\vspace*{-4pt}}
    {}{}

\patchcmd{\@maketitle}
    {\vspace*{24pt}}
    {\vspace*{10pt}}
    {}{}
\makeatother

\begin{document}
\maketitle

\footnotetext[2]{Corresponding author.}

\begin{abstract}
Diffusion models excel at plausible video generation and restoration, offering a promising approach for space-time video super-resolution (STVSR). However, extending these methods to arbitrary spatiotemporal resolutions remains challenging, as larger upscaling factors require denser target sampling grids, substantially increasing diffusion inference costs. This paper presents GaMEnhancer, a novel diffusion framework for efficient continuous STVSR with content-adaptive Gaussian modeling. Our key insight is to decode dense diffusion latents into a temporally continuous 2D Gaussian representation, enabling rendering at arbitrary spatiotemporal resolutions from shared latents with a fixed diffusion inference cost for a given canonical grid. Specifically, we propose a four-quadrant Gaussian construction mechanism that selects directional slots on a canonical spatiotemporal grid to adapt representation capacity to local content. Within this mechanism, directional offsets enable the adaptive placement of Gaussian centers, while a log-symmetric parameterization regularizes the covariance space for stable Gaussian modeling. To this end, we devise a specialized Gaussian decoder with a time-conditioned motion module that aligns neighboring features according to the relative query time, alongside lightweight branches for Gaussian slot activation and attribute prediction, supporting continuous STVSR. Extensive experiments across diverse benchmarks demonstrate the superiority of GaMEnhancer over state-of-the-art methods, with an inference speedup of over $47\times$ compared with VEnhancer.

\vspace{-0.4cm}
\end{abstract}

\begin{figure}[t]
    \centering
    \includegraphics[width=\columnwidth,pagebox=cropbox]{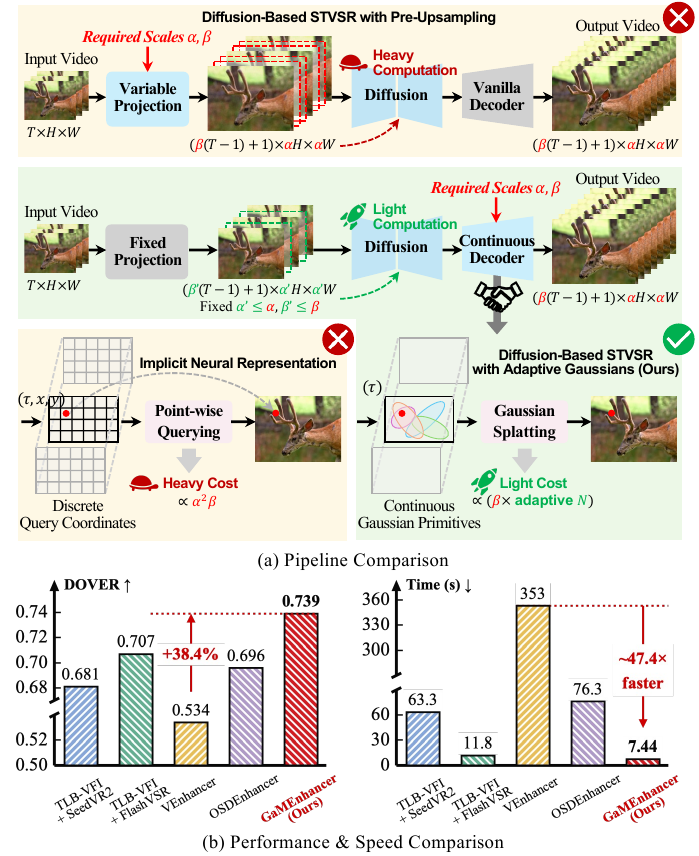}
    \vspace{-0.7cm}
    \caption{Pipeline and performance comparisons for diffusion-based C-STVSR. (a) Pre-upsampling ties diffusion costs to output scales, and point-wise INR decoding scales with sampling density. GaMEnhancer uses a fixed diffusion grid and rasterizes continuous content-adaptive Gaussians at arbitrary spatiotemporal scales. (b) DOVER~\cite{wu2023exploring} on YouHQ40~\cite{zhou2024upscale} and inference time for 33-frame $1080\times1920$ outputs on an NVIDIA RTX PRO 6000D, with spatial scale $\alpha=4$ and temporal scale $\beta=4$.}
    \label{fig:teaser}
    \vspace{-0.6cm}
\end{figure}

\section{Introduction}
\label{Introduction}
Space-time video super-resolution (STVSR)~\cite{xiang2020zooming,haris2020space,xiao2020space,hu2022spatial} jointly addresses video frame interpolation (VFI)~\cite{kye2026acevfi,seo2025bim,hong2026semantic} and video super-resolution (VSR)~\cite{zhang2024realviformer,xu2025videogigagan,chen2025dove}, aiming to reconstruct high-resolution (HR) and high-frame-rate (HFR) videos from sparse low-resolution (LR) and low-frame-rate (LFR) inputs within a unified framework. In recent years, diffusion models~\cite{ho2020denoising,rombach2022high,blattmann2023stable} have demonstrated considerable potential for plausible motion synthesis and fine-detail reconstruction across both constituent tasks~\cite{wang2025generative,marealtime,ma2026bi, yang2024motion,xie2025star,chen2026stcdit}. Building on these advances, diffusion-based STVSR~\cite{he2024venhancer,wei2026taming,chen2026diffst} improves perceptual quality under complex degradations over conventional approaches~\cite{zhang2025space,becker2025continuous,hu2023store}. However, these methods remain computationally demanding when accommodating diverse upscaling needs in practical applications, as larger required spatiotemporal scales lead to denser pre-upsampled grids and higher diffusion inference costs (Figure~\ref{fig:teaser}(a) top).

Although some approaches have explored arbitrary-time VFI~\cite{wang2025generative,zhu2025generative,zhang2026arbitrary,marealtime} or arbitrary-scale VSR~\cite{shang2024arbitrary,liu2026savsr++,li2026tais,youk2026avsr}, naively cascading such independent solutions not only falls short in jointly modeling spatial details and temporal dynamics but also leads to error accumulation and inference overhead. To jointly support arbitrary spatiotemporal scales, continuous STVSR (C-STVSR) methods~\cite{chen2022videoinr,chen2023motif,kim2025bf,wei2025evenhancer} predominantly adopt implicit neural representations (INRs)~\cite{sitzmann2020implicit,chen2021learning} to learn continuous mappings from spatiotemporal coordinates to RGB values without incorporating diffusion models. These methods reuse intermediate features across output scales but require neural decoding at each target location, making computational costs grow with sampling density (Figure~\ref{fig:teaser}(a) bottom left).

The above discussion motivates a shift from dense target-grid decoding toward compact explicit representations that support efficient and flexible spatiotemporal reconstruction within diffusion frameworks. Gaussian splatting~\cite{chen2025versatile,zohra2026hypergs,liu2025progressively} provides a promising foundation for this direction by representing video content with explicit 2D Gaussian primitives. For C-STVSR, Gaussian parameters can be predicted at arbitrary query timestamps independently of spatial sampling, enabling efficient rasterization at the requested output resolution. GS-STVSR~\cite{shi2026gs} adopts this approach in a non-diffusion setting, yet adapting Gaussian modeling for decoding diffusion latents presents three challenges: 1) Fixed Gaussian primitive budgets~\cite{hu2025gaussiansr,chen2025generalized,peng2026pixel,shi2026gs} cannot adapt the number of primitives to video content, resulting in redundancy for dense diffusion latents; 2) Directly estimating motion~\cite{shi2026gs} from degraded observations does not fully exploit the spatiotemporal information from diffusion models, potentially causing feature misalignment; 3) Fixed covariance prior banks~\cite{peng2026pixel,shi2026gs} stabilize estimation but constrain Gaussian geometries to mixtures of predefined covariances, limiting the flexibility of modeling for rich detail synthesis.

In this work, we present GaMEnhancer, an efficient diffusion framework for C-STVSR with content-adaptive Gaussian modeling (Figure~\ref{fig:teaser}(a) bottom right). Given an input video, latents are computed once via one-step diffusion on a fixed spatiotemporal grid and decoded into temporally continuous 2D Gaussians for efficient rasterization, decoupling costly diffusion inference from the required output scales. Specifically, we devise a four-quadrant Gaussian construction strategy that places four directional slots at each anchor of a canonical spatiotemporal grid. During training, Gaussian representations of ground-truth (GT) frames are constructed online to provide occupancy pseudo-labels for supervising slot activation. At inference, a single parallel forward pass selectively activates one to four Gaussian primitives per anchor according to local content. For the activated primitives, directional offsets enable adaptive placement of Gaussian centers, while a log-symmetric parameterization regularizes the covariance space for stable Gaussian modeling without predefined covariance banks.

To implement this construction, we develop a Gaussian decoder that extends the native diffusion decoder with a time-conditioned motion module (TCMM) and two lightweight branches. TCMM leverages contextual information from native multiscale features and the relative query time to adapt pretrained motion estimation blocks, aligning and fusing neighboring features into shared query features. A slot activation branch determines the active Gaussian slots, while an attribute prediction branch calibrates Gaussian centers and projects the corresponding covariance and color values from dense attribute fields onto these locations. The resulting Gaussian primitives are rasterized to reconstruct videos at arbitrary spatiotemporal scales. Extensive experiments across diverse benchmarks validate the superiority of GaMEnhancer, which achieves a 38.4\% improvement in DOVER~\cite{wu2023exploring} over VEnhancer~\cite{he2024venhancer} on YouHQ40~\cite{zhou2024upscale} with an inference speedup of over 47$\times$ (Figure~\ref{fig:teaser}(b)). Our main contributions are as follows:
\begin{itemize}
    \item We introduce GaMEnhancer, an efficient diffusion framework for C-STVSR via content-adaptive Gaussian modeling. Experiments validate its effectiveness and efficiency.

    \item We propose a four-quadrant Gaussian construction strategy with directional slot activation for content-adaptive representation capacity and log-symmetric parameterization for stable covariance modeling.

    \item We design a Gaussian decoder with the TCMM to achieve query-time feature alignment and lightweight Gaussian primitive prediction.
\end{itemize}

\begin{figure*}[t]
    \centering
    \includegraphics[width=\textwidth,pagebox=cropbox]{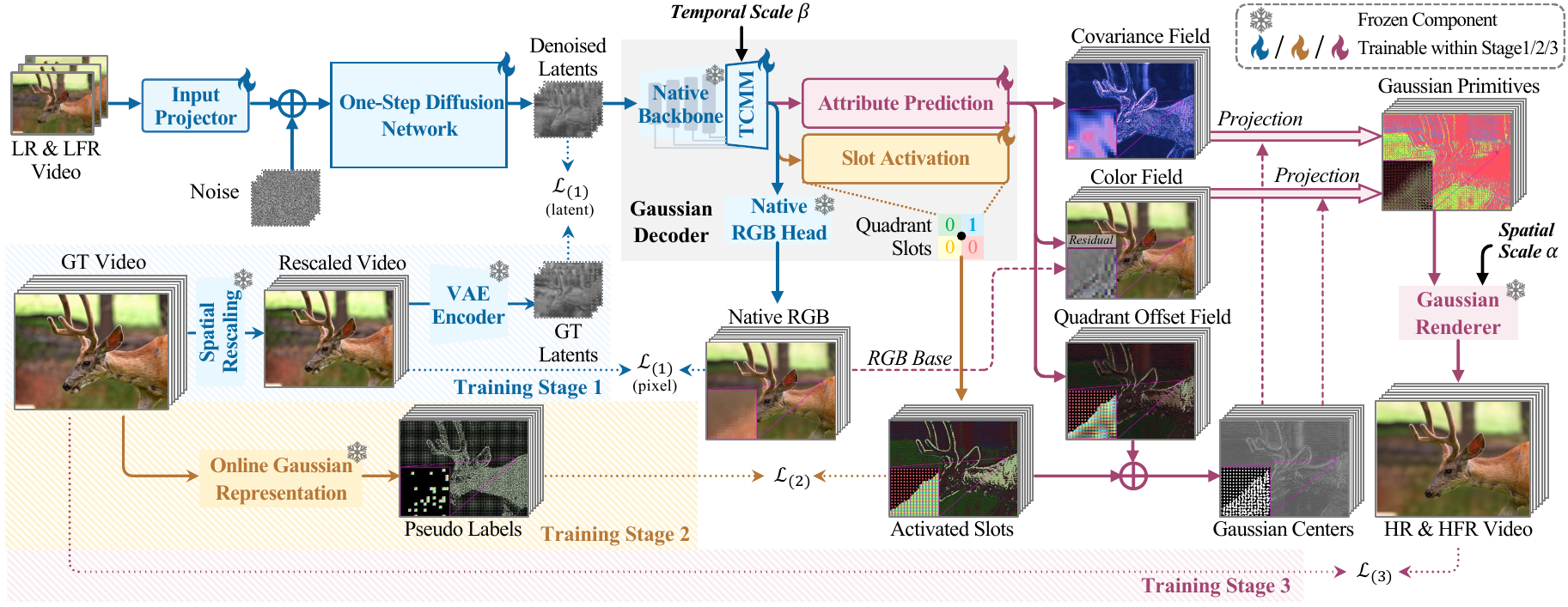}
    \vspace{-0.7cm}
    \caption{Overview of GaMEnhancer. After three-stage training, the Gaussian decoder converts one-step diffusion latents into content-adaptive Gaussians via a time-conditioned motion module (TCMM), slot activation, and attribute prediction, enabling C-STVSR.}
    \label{fig:framework}
    \vspace{-0.55cm}
\end{figure*}

\section{Related Work}
\label{RelatedWork}

\subsection{Space-Time Video Super-Resolution}
Early STVSR methods~\cite{haris2020space,xiang2020zooming,hu2022spatial,hu2023store,xu2021temporal} aim to jointly increase spatial resolution and frame rate at predefined discrete scaling factors within a unified framework. To improve flexibility, subsequent work has explored C-STVSR~\cite{chen2022videoinr,chen2023motif,kim2025bf,zhang2025space,wei2025evenhancer}, which supports arbitrary spatiotemporal scales. These methods often learn INRs and query pixel values at target spatiotemporal coordinates. V$^{3}$~\cite{becker2025continuous} encodes video into a 3D Fourier field to capture fine spatial details and smooth temporal dynamics. VEnhancer~\cite{he2024venhancer} pioneers generative STVSR by conditioning a pretrained video diffusion model~\cite{zhang2023i2vgen} on input keyframes through a video ControlNet~\cite{zhang2023adding}. OSDEnhancer~\cite{wei2026taming} introduces the first one-step diffusion framework for STVSR, with separate LoRAs~\cite{hu2021lora} progressively trained for temporal coherence and texture enrichment. DiffST~\cite{chen2026diffst} proposes cross-frame context aggregation and video representation guidance to enhance spatiotemporal modeling in diffusion. Our GaMEnhancer decodes latents generated by one-step diffusion into a temporally continuous 2D Gaussian representation, significantly improving inference efficiency and reconstruction quality under complex degradations.

\subsection{Gaussian Splatting Representation}
Gaussian splatting~\cite{kerbl20233d} represents scenes with explicit 3D Gaussian primitives, preserving the continuity of volumetric radiance fields while enabling efficient reconstruction and real-time rendering~\cite{yu2024mip,shen2025gamba,kong2025generative}. Its success has inspired Gaussian representations for images~\cite{zhang2024gaussianimage,zhang2025image,zeng2025instant,zhu2025large,li2026gaussianimage++} and videos~\cite{bond2025gaussianvideo,zohra2026hypergs,liu2025progressively}. GaussianImage~\cite{zhang2024gaussianimage} uses compact, expressive 2D Gaussian representations for image compression and efficient rendering. Image-GS~\cite{zhang2025image} adaptively allocates and optimizes anisotropic colored 2D Gaussians for image reconstruction. GaussianVideo~\cite{bond2025gaussianvideo} integrates camera motion modeling with hierarchical 3D Gaussian representations for video reconstruction. Recent methods~\cite{hu2025gaussiansr,chen2025generalized,peng2026pixel} transform discrete pixels into continuous Gaussian fields for scale-aware rendering in arbitrary-scale image super-resolution. GS-STVSR~\cite{shi2026gs} models Gaussian primitives through continuous motion to avoid dense grid-based queries in C-STVSR. Our work integrates content-adaptive 2D Gaussian splatting into a diffusion framework for C-STVSR, enabling plausible generation at arbitrary spatiotemporal scales.

\section{Proposed Method}
\label{ProposedMethod}

Let $I_i^{\mathrm{in}},I_{i+1}^{\mathrm{in}}\in\mathbb{R}^{H\times W\times 3}$ denote two consecutive RGB frames from an LR and LFR video stream $\mathbf{I}^{\mathrm{in}}$. Our goal is to generate the corresponding HR and HFR version $\mathbf{I}^{\mathrm{out}}$. Given a spatial scale $\alpha\geq1$ and a temporal scale $\beta\in\mathbb{N}_{+}$, the outputs between consecutive input frames $I_i^{\mathrm{in}}$ and $I_{i+1}^{\mathrm{in}}$ are $\{I_{\tau_j}^{\mathrm{out}}\}_{j=0}^{\beta}$, where $\tau_j=i+j/\beta$ denotes the $j$-th target timestamp within the $i$-th input interval $[i,i+1]$, and $I_{\tau_j}^{\mathrm{out}}\in\mathbb{R}^{\alpha H\times\alpha W\times3}$.

\subsection{Overall Framework}
\label{sec:overall_framework}
As illustrated in Figure~\ref{fig:framework}, GaMEnhancer builds on a pretrained video diffusion model~\cite{zhuang2026flashvsr}. We first project $\mathbf{I}^{\mathrm{in}}$ onto a denser canonical spatiotemporal grid using spatial and temporal factors $\alpha'\leq\alpha$ and $\beta'\leq\beta$ to increase latent capacity for detail and motion synthesis. Each factor takes a preset value unless that value exceeds the corresponding requested scale, in which case the densification is skipped. Conditioned on the projected input, an adapted one-step diffusion network restores shared latents $\hat{\mathbf{z}}$ from noisy latents. Our Gaussian decoder then reconstructs $\mathbf{I}^{\mathrm{out}}$ from these latents at the requested spatiotemporal scales.

Following recent advances in Gaussian splatting for image and video representation~\cite{zhang2024gaussianimage,zhang2025image,bond2025gaussianvideo,liu2025progressively}, we model each output frame in $\mathbf{I}^{\mathrm{out}}$ using a content-adaptive set of 2D Gaussian primitives. At the target timestamp $\tau_j$, the continuous frame signal $I_{\tau_j}^{\mathrm{out}}(p)$ is represented by summing 2D Gaussian primitives:
\begin{equation}
I_{\tau_j}^{\mathrm{out}}(p)
=\sum_{n=1}^N G_n(p),
\label{eq:1}
\end{equation}
where $p$ denotes a spatial coordinate and $N$ is the number of active primitives determined by local content. Each primitive $G_n$ is defined as
\begin{equation}
G_n(p)
=\gamma_n\cdot \exp{[
-\frac{1}{2}(p-\mu_n)^\top
\Sigma_n^{-1}(p-\mu_n)]},
\label{eq:2}
\end{equation}
where $\mu_n$, $\Sigma_n$, and $\gamma_n$ denote its center, covariance matrix, and RGB color, respectively. The temporal scale $\beta$ determines $\tau_j$, while the spatial scale $\alpha$ controls sampling coordinates during rasterization, enabling rendering at arbitrary spatiotemporal scales. The core of our framework is to derive Gaussian primitives $\{G_n\}_{n=1}^{N}$ with content-adaptive capacity $N$ and parameters $\{\mu_n,\Sigma_n,\gamma_n\}$ at arbitrary query timestamps $\tau_j$ from the denoised dense latents $\hat{\mathbf{z}}$.

\subsection{Four-Quadrant Gaussian Construction}

\label{sec:gaussian_construction}
Since the compressed latent $\hat{\mathbf{z}}$ provides limited spatiotemporal granularity for Gaussian placement and capacity allocation, we map it back onto the canonical spatiotemporal grid for four-quadrant Gaussian construction. For content-adaptive Gaussian modeling, we directly predict the activation of four directional candidate slots at each grid anchor in parallel, rather than relying on iterative Gaussian allocation~\cite{zeng2026air,chen2026locality,federico2026learning}. This adapts local primitive counts and total capacity to the content. Each active directional slot specifies a primitive $G_n$ with center $\mu_n$, covariance $\Sigma_n$, and color $\gamma_n$.

\begin{figure}[t]
    \centering
    \includegraphics[
        width=0.95\linewidth,
        pagebox=cropbox
    ]{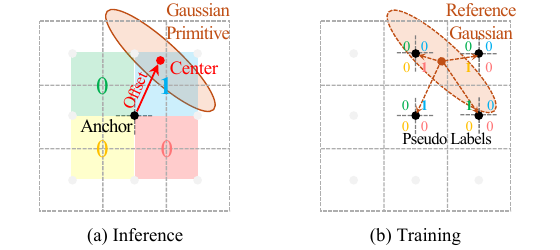}
    \vspace{-0.3cm}
    \caption{Illustration of four-quadrant Gaussian construction during (a) inference and (b) training.}
    \label{fig:gaussian_construction}
    \vspace{-0.6cm}
\end{figure}

\noindent\textbf{Activation and Center.}
For a query timestamp $\tau_j$, each spatial anchor $a$ on the $\alpha'H\times\alpha'W$ canonical grid hosts four candidate slots indexed by $q\in\{\mathrm{I},\mathrm{II},\mathrm{III},\mathrm{IV}\}$, corresponding to the upper-right, upper-left, lower-left, and lower-right quadrants, respectively. The pair $(a,q)$ identifies a candidate slot whose potential Gaussian center is
\begin{equation}
\mu_{a,q}=a+s_q\odot d_{a,q},
\qquad d_{a,q}\in(0,1)^2,
\label{eq:quadrant_center}
\end{equation}
where $s_q\in\{(-1,-1),(1,-1),(-1,1),(1,1)\}$ is the fixed direction vector corresponding to quadrant $q$, and $d_{a,q}$ is the offset magnitude predicted at $\tau_j$. Coordinates are measured in canonical pixels. As illustrated in Figure~\ref{fig:gaussian_construction}(a), each slot constrains its center to a unit square adjacent to its anchor, with overlapping placement regions supporting local Gaussian densification through the selective activation of slots from neighboring anchors. These slots retain distinct anchor and quadrant identities, allowing primitives in overlapping regions to learn different parameters. At the timestamp $\tau_j$, one to four slots per anchor are activated in parallel according to local content. Each activated slot $(a,q)$ instantiates a Gaussian primitive $G_n$ with center $\mu_n=\mu_{a,q}$, yielding a representation $\{G_n\}_{n=1}^{N}$ with content-adaptive local primitive counts and total capacity $N$.

To provide content-aware allocation guidance for slot activation, a Gaussian representation model~\cite{zeng2026air} extracts centers from GT frames online during training. As illustrated in Figure~\ref{fig:gaussian_construction}(b), each center is mapped to the canonical grid and marks the corresponding quadrant slot at up to four valid neighboring anchors as occupied. Slots whose placement regions contain at least one center receive label $1$, and the others receive $0$, forming binary occupancy pseudo-labels. Subsequent optimization of center placement under reconstruction supervision compensates for geometric inaccuracies in the reference Gaussian layout.

\noindent\textbf{Covariance.}
Each active Gaussian primitive $G_n$ requires a symmetric positive definite covariance matrix $\Sigma_n$:
\begin{equation}
\Sigma_n=
\begin{bmatrix}
\sigma_{xx,n} & \sigma_{xy,n}\\
\sigma_{xy,n} & \sigma_{yy,n}
\end{bmatrix}\succ0,
\label{eq:covariance_structure}
\end{equation}
where $\Sigma_n\succ0$ indicates the matrix is positive definite. We adopt a bounded log-symmetric parameterization to regularize the covariance space by constraining Gaussian scale and anisotropy, while retaining geometric flexibility without predefined covariance banks~\cite{hu2025gaussiansr,peng2026pixel,shi2026gs}.

For each primitive, three coefficients $u_{xx,n},u_{xy,n},u_{yy,n}$, bounded in $(-1,1)$, define a symmetric log matrix $L_n$:
\begin{equation}
\begin{aligned}
L_n
&=\operatorname{diag}(2\log s_{0x},2\log s_{0y})+r\left[
\begin{array}{cc}
u_{xx,n} & u_{xy,n}\\
u_{xy,n} & u_{yy,n}
\end{array}
\right],\\
\Sigma_n
&=\operatorname{expm}(L_n)+\epsilon\operatorname{diag}(1,1),
\end{aligned}
\label{eq:log_covariance}
\end{equation}
where $s_{0x}=s_{0y}=1$ specifies a one-pixel reference scale along both canonical axes, and $r>0$ controls the range of log-space deviations. Here, $\operatorname{expm}(\cdot)$ denotes the matrix exponential and $\operatorname{diag}(1,1)$ is the identity matrix. The matrix exponential of symmetric $L_n$ ensures positive definiteness, while $\epsilon>0$ provides an eigenvalue floor.

\noindent\textbf{Color.}
Given the strong prior provided by the RGB output of the native decoder, we refine this output with a learned residual to obtain the color $\gamma_n$ of each active Gaussian primitive $G_n$. The following subsection describes how the decoder estimates all Gaussian parameters defined above.

\begin{figure}[t]
    \centering
    \includegraphics[
        width=\linewidth,
        pagebox=cropbox
    ]{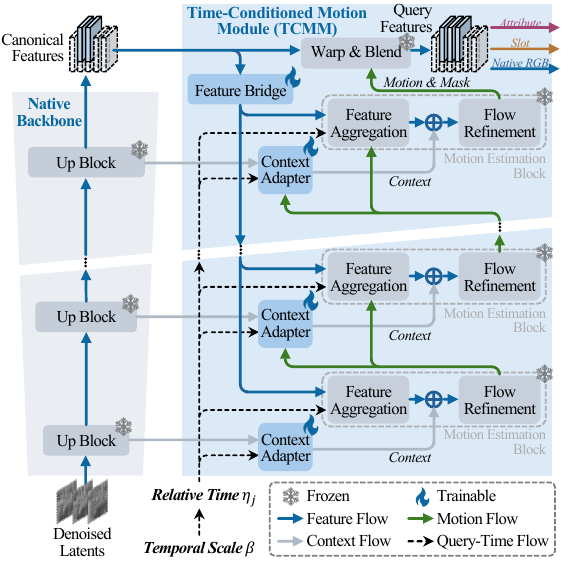}
    \vspace{-0.6cm}
    \caption{Architecture of TCMM in the Gaussian decoder.}
    \label{fig:amm}
    \vspace{-0.6cm}
\end{figure}

\subsection{Gaussian Decoder}
\label{sec:gaussian_decoder}

Our Gaussian decoder augments the native decoder with a time-conditioned motion module (TCMM) and lightweight branches for Gaussian slot activation and attribute prediction, as shown in Figure~\ref{fig:framework}. The native decoder converts $\hat{\mathbf{z}}$ into canonical features $\{\hat{F}_{\tau_{j'}}\}_{j'=0}^{\beta'}$ before the native RGB head, where $\tau_{j'}=i+j'/\beta'$ denotes the $j'$-th canonical timestamp within the $i$-th input interval $[i,i+1]$. Each feature $\hat{F}_{\tau_{j'}}\in\mathbb{R}^{\alpha'H\times\alpha'W\times C}$ lies on the canonical grid with $C$ feature channels. To promote temporal consistency across queries, TCMM aligns and fuses neighboring canonical features at $\tau_{j'}$ and $\tau_{j'+1}$ for each intermediate query timestamp $\tau_j$. The resulting query feature $\hat{F}_{\tau_j}$ is shared by the native RGB head and both Gaussian prediction branches, with the consistent Gaussian construction rules applied across query timestamps to promote temporal coherence.

Conditioned on the normalized relative query time $\eta_j=(\tau_j-\tau_{j'})/(\tau_{j'+1}-\tau_{j'})$ of query timestamp $\tau_j$, TCMM uses a coarse-to-fine cascade of frozen pretrained motion estimation blocks~\cite{huang2022real}, each comprising feature aggregation and flow refinement (Figure~\ref{fig:amm}). A shared feature bridge transforms canonical features into the inputs required by feature aggregation. To supplement the limited information from the neighboring feature pair, we incorporate context from the corresponding native decoder level. This context is aligned using motion flows from the preceding level, transformed by a lightweight time-conditioned context adapter, and added to the aggregated features. Flow refinement then updates the motion flows and a blending mask to guide alignment at the next finer level. The final motion flows and mask warp and blend neighboring canonical features into the shared query feature $\hat{F}_{\tau_j}$. At canonical timestamps, the corresponding canonical feature is used directly.

The shared query feature $\hat{F}_{\tau_j}$ is fed into the slot activation and attribute prediction branches. The activation branch predicts four probabilities per anchor, retaining slots with a probability of at least $0.5$ and always keeping the most probable slot. Meanwhile, the prediction branch uses a shared residual block and three separate heads to predict dense Gaussian attribute fields~\cite{wang2026fast} for offsets, covariance, and color in parallel. Attributes are then obtained by projection, avoiding the point-wise neural queries required by INRs~\cite{sitzmann2020implicit}. For each active slot, we apply a sigmoid to the offset predicted at its anchor to obtain $d_{a,q}$ and compute $\mu_n$ using Eq.~\eqref{eq:quadrant_center}. Covariance and color fields are shared across slots, with their values projected onto $\mu_n$. We apply tanh to the three projected raw covariance predictions to obtain the bounded coefficients $\{u_{xx,n},u_{xy,n},u_{yy,n}\}$ in Eq.~\eqref{eq:log_covariance}, yielding $\Sigma_n$. The color $\gamma_n$ is obtained from the dense color field formed by adding the predicted residual to the native RGB output. Based on Eq.~\eqref{eq:1}, we transform $\mu_n$ and $\Sigma_n$ from canonical to output pixel coordinates using the spatial scale $\alpha$ and reconstruct $I_{\tau_j}^{\mathrm{out}}$ through Gaussian rasterization~\cite{zhang2025image}.

\subsection{Training}
\label{sec:training}

To stabilize the transfer from pretrained diffusion to adaptive Gaussian reconstruction, we progressively adapt shared features, learn slot activation, and optimize attribute prediction in three training stages, as shown in Figure~\ref{fig:framework}.

\noindent\textbf{Stage 1. Shared feature adaptation.}
We first adapt the pretrained diffusion model and input projector for one-step STVSR at canonical timestamps and then jointly train them with the feature bridge and context adapters in TCMM, keeping the native decoder and native RGB head frozen. The native RGB head maps the shared query features to RGB predictions $\mathbf{I}^{\mathrm{rgb}}$, allowing reconstruction supervision to guide feature adaptation. Since the native decoder does not support arbitrary spatial scaling, we rescale the GT video $\mathbf{I}^{\mathrm{gt}}$ to match its output resolution for supervision. The objective is
\begin{equation}
\mathcal{L}_{(1)}
=\mathcal{L}_{\mathrm{lat}}
(\hat{\mathbf{z}},\mathbf{z}^{\mathrm{gt}})
+\mathcal{L}_{\mathrm{rec}}
(\mathbf{I}^{\mathrm{rgb}},\mathbf{I}^{\mathrm{gt}}),
\end{equation}
where $\mathcal{L}_{\mathrm{lat}}$ measures MSE against GT latents $\mathbf{z}^{\mathrm{gt}}$ encoded by the frozen VAE, and $\mathcal{L}_{\mathrm{rec}}$ combines MSE and LPIPS~\cite{zhang2018unreasonable} losses to supervise pixel reconstruction using $\mathbf{I}^{\mathrm{gt}}$.

\begin{table*}[!t]
    \centering
    \caption{Quantitative comparisons on multiple datasets including synthetic datasets UDM10~\cite{yi2019progressive}, SPMCS~\cite{tao2017detail}, and YouHQ40~\cite{zhou2024upscale}, and real-world datasets VideoLQ~\cite{chan2022investigating} and MovieLQ~\cite{yu2026sparkvsr}. The best and second-best results are marked in \bestresult{red} and \secondresult{blue}, respectively.}
    \vspace{-0.2cm}
    \label{tab:main_results}
    \begingroup
    \fontsize{6.5}{7.4}\selectfont
    \setlength{\tabcolsep}{0.5pt}
    \renewcommand{\arraystretch}{1.04}
    \resizebox{\textwidth}{!}{%
    \begin{tabular}{@{}c|c|*{3}{C{36pt}}|*{3}{C{36pt}}|*{5}{C{30.5pt}}|*{2}{C{37.75pt}}|C{42pt}@{}}
    \hline
\multirow{3}{*}{Datasets} & \multirow{3}{*}{Metrics} & \multicolumn{3}{c|}{TLB-VFI~\cite{lyu2025tlb}} & \multicolumn{3}{c|}{LDF-VFI~\cite{peng2026towards}} & \multirow{3}{*}{\shortstack{VideoINR\\\cite{chen2022videoinr}}} & \multirow{3}{*}{\shortstack{MoTIF\\\cite{chen2023motif}}} & \multirow{3}{*}{\shortstack{BF-STVSR\\\cite{kim2025bf}}} & \multirow{3}{*}{\shortstack{STNO\\\cite{zhang2025space}}} & \multirow{3}{*}{\shortstack{V$^{3}$\\\cite{becker2025continuous}}} & \multirow{3}{*}{\shortstack{VEnhancer\\\cite{he2024venhancer}}} & \multirow{3}{*}{\shortstack{OSDEnhancer\\\cite{wei2026taming}}} & \multirow{3}{*}{\shortstack{\textbf{GaMEnhancer}\\\textbf{(Ours)}}} \\
    \cline{3-8}
 & & SeedVR2 & FlashVSR & Stream- & SeedVR2 & FlashVSR & Stream- & & & & & & & & \\
 & & \cite{wang2025seedvr2} & \cite{zhuang2026flashvsr} & DiffVSR~\cite{shiu2026stream} & \cite{wang2025seedvr2} & \cite{zhuang2026flashvsr} & DiffVSR~\cite{shiu2026stream} & & & & & & & & \\
    \hline
\multirow{8}{*}{\rotatebox{90}{\shortstack{UDM10\\\cite{yi2019progressive}}}} & PSNR$\uparrow$ & 22.91 & 23.22 & 23.56 & 21.97 & 21.91 & 22.51 & 24.92 & 24.52 & 24.79 & 24.29 & 24.58 & 21.32 & \bestresult{25.98} & \secondresult{25.12} \\
 & SSIM$\uparrow$ & 0.595 & 0.650 & 0.632 & 0.605 & 0.634 & 0.628 & 0.708 & 0.690 & 0.700 & 0.716 & 0.607 & 0.650 & \bestresult{0.748} & \secondresult{0.722} \\
 & LPIPS$\downarrow$ & 0.426 & 0.304 & 0.525 & 0.426 & 0.321 & 0.531 & 0.363 & 0.400 & 0.373 & 0.450 & 0.535 & 0.473 & \secondresult{0.261} & \bestresult{0.244} \\
 & FloLPIPS$\downarrow$ & 0.426 & 0.309 & 0.508 & 0.436 & 0.336 & 0.531 & 0.367 & 0.405 & 0.379 & 0.452 & 0.552 & 0.454 & \secondresult{0.269} & \bestresult{0.260} \\
 & CLIP-IQA$\uparrow$ & 0.366 & \secondresult{0.503} & 0.167 & 0.331 & 0.476 & 0.166 & 0.295 & 0.301 & 0.295 & 0.232 & 0.193 & 0.269 & \bestresult{0.510} & 0.488 \\
 & MANIQA$\uparrow$ & 0.230 & \bestresult{0.345} & 0.131 & 0.198 & 0.320 & 0.143 & 0.184 & 0.188 & 0.181 & 0.171 & 0.108 & 0.220 & \secondresult{0.337} & 0.336 \\
 & FasterVQA$\uparrow$ & 0.656 & 0.783 & 0.321 & 0.392 & 0.730 & 0.141 & 0.699 & 0.747 & 0.735 & 0.351 & 0.208 & 0.620 & \bestresult{0.834} & \secondresult{0.796} \\
 & DOVER$\uparrow$ & 0.332 & \secondresult{0.530} & 0.089 & 0.219 & 0.468 & 0.067 & 0.297 & 0.369 & 0.342 & 0.211 & 0.110 & 0.418 & \bestresult{0.573} & 0.523 \\
    \hline
\multirow{8}{*}{\rotatebox{90}{\shortstack{SPMCS\\\cite{tao2017detail}}}} & PSNR$\uparrow$ & 20.70 & 21.42 & 21.86 & 20.36 & 20.77 & 21.31 & 22.89 & 22.83 & 22.87 & \secondresult{22.97} & 22.78 & 18.57 & \bestresult{23.15} & 22.18 \\
 & SSIM$\uparrow$ & 0.499 & 0.527 & 0.533 & 0.494 & 0.510 & 0.522 & 0.584 & 0.583 & 0.582 & \bestresult{0.601} & 0.539 & 0.475 & \secondresult{0.600} & 0.569 \\
 & LPIPS$\downarrow$ & 0.356 & 0.300 & 0.565 & 0.373 & 0.321 & 0.585 & 0.404 & 0.392 & 0.396 & 0.530 & 0.525 & 0.550 & \secondresult{0.293} & \bestresult{0.263} \\
 & FloLPIPS$\downarrow$ & 0.351 & 0.289 & 0.542 & 0.374 & 0.323 & 0.573 & 0.394 & 0.376 & 0.386 & 0.521 & 0.495 & 0.539 & \secondresult{0.273} & \bestresult{0.248} \\
 & CLIP-IQA$\uparrow$ & \bestresult{0.564} & 0.507 & 0.200 & 0.518 & 0.501 & 0.184 & 0.269 & 0.293 & 0.282 & 0.243 & 0.183 & 0.322 & \secondresult{0.542} & 0.521 \\
 & MANIQA$\uparrow$ & \secondresult{0.400} & 0.387 & 0.158 & 0.350 & 0.370 & 0.161 & 0.204 & 0.214 & 0.214 & 0.200 & 0.124 & 0.254 & 0.385 & \bestresult{0.438} \\
 & FasterVQA$\uparrow$ & 0.702 & 0.788 & 0.265 & 0.635 & 0.758 & 0.185 & 0.569 & 0.592 & 0.574 & 0.369 & 0.267 & 0.619 & \secondresult{0.807} & \bestresult{0.808} \\
 & DOVER$\uparrow$ & 0.439 & \secondresult{0.503} & 0.100 & 0.404 & 0.485 & 0.088 & 0.273 & 0.274 & 0.292 & 0.198 & 0.130 & 0.384 & 0.486 & \bestresult{0.523} \\
    \hline
\multirow{8}{*}{\rotatebox{90}{\shortstack{YouHQ40\\\cite{zhou2024upscale}}}} & PSNR$\uparrow$ & 22.09 & 21.89 & 22.98 & 22.14 & 21.73 & 22.80 & \secondresult{23.50} & 23.15 & 23.38 & 23.03 & 23.45 & 20.30 & \bestresult{23.85} & 22.90 \\
 & SSIM$\uparrow$ & 0.596 & 0.573 & 0.612 & 0.599 & 0.570 & 0.609 & 0.635 & 0.624 & 0.630 & \secondresult{0.636} & 0.566 & 0.572 & \bestresult{0.657} & 0.617 \\
 & LPIPS$\downarrow$ & 0.315 & \secondresult{0.296} & 0.506 & 0.326 & 0.300 & 0.512 & 0.395 & 0.387 & 0.378 & 0.512 & 0.549 & 0.514 & 0.297 & \bestresult{0.264} \\
 & FloLPIPS$\downarrow$ & 0.322 & \secondresult{0.302} & 0.496 & 0.332 & 0.304 & 0.500 & 0.407 & 0.398 & 0.393 & 0.520 & 0.552 & 0.504 & 0.304 & \bestresult{0.270} \\
 & CLIP-IQA$\uparrow$ & 0.478 & 0.526 & 0.190 & 0.435 & \secondresult{0.528} & 0.197 & 0.295 & 0.344 & 0.330 & 0.264 & 0.221 & 0.319 & 0.504 & \bestresult{0.562} \\
 & MANIQA$\uparrow$ & 0.301 & \secondresult{0.356} & 0.151 & 0.270 & 0.352 & 0.157 & 0.187 & 0.200 & 0.200 & 0.191 & 0.141 & 0.251 & 0.323 & \bestresult{0.361} \\
 & FasterVQA$\uparrow$ & 0.843 & 0.876 & 0.380 & 0.836 & 0.876 & 0.329 & 0.776 & 0.807 & 0.800 & 0.468 & 0.310 & 0.600 & \secondresult{0.885} & \bestresult{0.886} \\
 & DOVER$\uparrow$ & 0.681 & 0.707 & 0.295 & 0.672 & \secondresult{0.710} & 0.277 & 0.506 & 0.532 & 0.553 & 0.412 & 0.355 & 0.534 & 0.696 & \bestresult{0.739} \\
    \hline
\multirow{4}{*}{\rotatebox{90}{\shortstack{VideoLQ\\\cite{chan2022investigating}}}} & CLIP-IQA$\uparrow$ & 0.224 & 0.382 & 0.189 & 0.227 & \secondresult{0.387} & 0.189 & 0.247 & 0.262 & 0.245 & 0.218 & 0.234 & 0.290 & 0.365 & \bestresult{0.401} \\
 & MANIQA$\uparrow$ & 0.217 & \secondresult{0.294} & 0.158 & 0.205 & 0.293 & 0.155 & 0.189 & 0.200 & 0.203 & 0.191 & 0.184 & 0.252 & 0.284 & \bestresult{0.295} \\
 & FasterVQA$\uparrow$ & 0.657 & \bestresult{0.799} & 0.492 & 0.604 & \secondresult{0.792} & 0.369 & 0.638 & 0.651 & 0.661 & 0.409 & 0.308 & 0.637 & 0.772 & 0.791 \\
 & DOVER$\uparrow$ & 0.478 & \bestresult{0.590} & 0.336 & 0.455 & \secondresult{0.583} & 0.322 & 0.413 & 0.437 & 0.428 & 0.307 & 0.298 & 0.452 & 0.526 & 0.571 \\
    \hline
\multirow{4}{*}{\rotatebox{90}{\shortstack{MovieLQ\\\cite{yu2026sparkvsr}}}} & CLIP-IQA$\uparrow$ & 0.193 & \secondresult{0.510} & 0.198 & 0.202 & 0.507 & 0.193 & 0.251 & 0.383 & 0.295 & 0.236 & 0.234 & 0.319 & 0.366 & \bestresult{0.515} \\
 & MANIQA$\uparrow$ & 0.159 & \secondresult{0.324} & 0.142 & 0.159 & 0.319 & 0.153 & 0.191 & 0.244 & 0.220 & 0.185 & 0.154 & 0.251 & 0.271 & \bestresult{0.345} \\
 & FasterVQA$\uparrow$ & 0.383 & \secondresult{0.863} & 0.364 & 0.424 & \secondresult{0.863} & 0.262 & 0.656 & 0.752 & 0.715 & 0.355 & 0.402 & 0.722 & 0.836 & \bestresult{0.864} \\
 & DOVER$\uparrow$ & 0.274 & \secondresult{0.568} & 0.195 & 0.292 & \bestresult{0.569} & 0.169 & 0.329 & 0.425 & 0.366 & 0.236 & 0.250 & 0.402 & 0.486 & 0.563 \\
    \hline
    \end{tabular}}
    \endgroup
\vspace{-0.2cm}
\end{table*}

\begin{table*}[!t]
    \centering
    \caption{Quantitative comparisons with state-of-the-art STVSR methods at continuous temporal and spatial scales on GoPro~\cite{nah2017deep}.}
\vspace{-0.2cm}
    \label{tab:gopro_results}
    \begingroup
    \fontsize{6.5}{7.5}\selectfont
    \setlength{\tabcolsep}{0.5pt}
    \renewcommand{\arraystretch}{1.18}
    \resizebox{\textwidth}{!}{%
    \begin{tabular}{@{}c|c|*{5}{C{30pt}C{30pt}}|*{2}{C{30pt}C{30pt}}|C{30pt}C{30pt}@{}}
    \hline
\multirow{2}{*}{\shortstack{Temporal\\scale}} & \multirow{2}{*}{\shortstack{Spatial\\scale}} & \multicolumn{2}{c}{VideoINR~\cite{chen2022videoinr}} & \multicolumn{2}{c}{MoTIF~\cite{chen2023motif}} & \multicolumn{2}{c}{BF-STVSR~\cite{kim2025bf}} & \multicolumn{2}{c}{STNO~\cite{zhang2025space}} & \multicolumn{2}{c|}{V$^{3}$~\cite{becker2025continuous}} & \multicolumn{2}{c}{VEnhancer~\cite{he2024venhancer}} & \multicolumn{2}{c|}{OSDEnhancer~\cite{wei2026taming}} & \multicolumn{2}{c}{\textbf{GaMEnhancer (Ours)}} \\
 & & LPIPS$\downarrow$ & FloLPIPS$\downarrow$ & LPIPS$\downarrow$ & FloLPIPS$\downarrow$ & LPIPS$\downarrow$ & FloLPIPS$\downarrow$ & LPIPS$\downarrow$ & FloLPIPS$\downarrow$ & LPIPS$\downarrow$ & FloLPIPS$\downarrow$ & LPIPS$\downarrow$ & FloLPIPS$\downarrow$ & LPIPS$\downarrow$ & FloLPIPS$\downarrow$ & LPIPS$\downarrow$ & FloLPIPS$\downarrow$ \\
    \hline
$\beta=8$ & $\alpha=4$ & 0.305 & 0.300 & 0.297 & 0.295 & 0.276 & 0.274 & 0.308 & 0.315 & 0.494 & 0.490 & 0.541 & 0.535 & \secondresult{0.269} & \secondresult{0.263} & \bestresult{0.223} & \bestresult{0.222} \\
    \hline
\multirow{3}{*}{$\beta=1$} & $\alpha=8$ & 0.436 & 0.426 & 0.418 & 0.411 & 0.448 & 0.437 & 0.424 & 0.410 & 0.576 & 0.569 & 0.545 & 0.532 & \secondresult{0.302} & \secondresult{0.295} & \bestresult{0.245} & \bestresult{0.235} \\
 & $\alpha=12$ & 0.520 & 0.513 & 0.507 & 0.501 & 0.535 & 0.528 & 0.512 & 0.503 & 0.651 & 0.643 & 0.622 & 0.613 & \secondresult{0.353} & \secondresult{0.341} & \bestresult{0.343} & \bestresult{0.331} \\
 & $\alpha=16$ & 0.598 & 0.591 & 0.566 & 0.562 & 0.555 & 0.552 & 0.586 & 0.577 & 0.680 & 0.673 & 0.690 & 0.675 & \bestresult{0.412} & \bestresult{0.396} & \secondresult{0.425} & \secondresult{0.417} \\
    \hline
\multirow{3}{*}{$\beta=6$} & $\alpha=8$ & 0.434 & 0.435 & 0.409 & 0.403 & 0.430 & 0.427 & 0.349 & 0.351 & 0.571 & 0.567 & 0.716 & 0.717 & \secondresult{0.321} & \secondresult{0.314} & \bestresult{0.259} & \bestresult{0.257} \\
 & $\alpha=12$ & 0.516 & 0.509 & 0.499 & 0.487 & 0.525 & 0.517 & 0.452 & 0.450 & 0.622 & 0.619 & 0.748 & 0.749 & \secondresult{0.375} & \secondresult{0.363} & \bestresult{0.350} & \bestresult{0.347} \\
 & $\alpha=16$ & 0.592 & 0.583 & 0.567 & 0.558 & 0.557 & 0.550 & 0.546 & 0.540 & 0.653 & 0.648 & 0.773 & 0.773 & \secondresult{0.432} & \bestresult{0.417} & \bestresult{0.430} & \secondresult{0.426} \\
    \hline
\multirow{3}{*}{$\beta=12$} & $\alpha=8$ & 0.431 & 0.432 & 0.418 & 0.421 & 0.448 & 0.448 & 0.381 & 0.392 & 0.584 & 0.583 & 0.737 & 0.738 & \secondresult{0.350} & \secondresult{0.347} & \bestresult{0.286} & \bestresult{0.286} \\
 & $\alpha=12$ & 0.512 & 0.506 & 0.504 & 0.498 & 0.536 & 0.531 & 0.473 & 0.480 & 0.630 & 0.630 & 0.759 & 0.760 & \secondresult{0.399} & \secondresult{0.392} & \bestresult{0.369} & \bestresult{0.369} \\
 & $\alpha=16$ & 0.587 & 0.580 & 0.569 & 0.563 & 0.573 & 0.567 & 0.556 & 0.559 & 0.657 & 0.654 & 0.784 & 0.784 & \secondresult{0.450} & \bestresult{0.440} & \bestresult{0.444} & \secondresult{0.443} \\
    \hline
    \end{tabular}}
    \endgroup
\vspace{-0.4cm}
\end{table*}

\noindent\textbf{Stage 2. Slot activation learning.}
We train only the slot activation branch using the occupancy pseudo-labels defined in Sec.~\ref{sec:gaussian_construction}. Each slot is supervised through weighted binary cross-entropy with focal modulation on negative slots. The per-slot loss is
\begin{equation}
\mathcal{L}_{(2)}
=-\lambda_{\mathrm{pos}}y\log\rho_{a,q}-(1-y)\rho_{a,q}^{0.5}\log(1-\rho_{a,q}),
\end{equation}
where $\rho_{a,q}$ is the activation probability of slot $(a,q)$, $y$ is its pseudo label, and $\lambda_{\mathrm{pos}}=5$ is the positive-slot weight.

\noindent\textbf{Stage 3. Attribute prediction optimization.}
We train only the attribute prediction branch through differentiable attribute projection and Gaussian rasterization, using reconstruction and quality losses on the rendered frames:
\begin{equation}
\mathcal{L}_{(3)}
=\mathcal{L}_{\mathrm{rec}}
(\mathbf{I}^{\mathrm{out}},\mathbf{I}^{\mathrm{gt}})+\lambda_{\mathrm{nqa}}\mathcal{L}_{\mathrm{nqa}}
(\mathbf{I}^{\mathrm{out}}),
\end{equation}
where $\mathcal{L}_{\mathrm{nqa}}$ is the no-reference quality assessment loss~\cite{wei2026taming} with weight $\lambda_{\mathrm{nqa}}=0.1$.

\section{Experiments}
\label{Experiments}

\subsection{Experimental Settings}
\label{sec:ExperimentalSettings}
\noindent\textbf{Datasets.}
Following prior work~\cite{wei2026taming}, we train GaMEnhancer jointly on HQ-VSR~\cite{chen2025dove}, Adobe240~\cite{su2017deep} videos, and DIV2K~\cite{agustsson2017ntire} images. Temporal degradation for sparse inputs is achieved by subsampling the original sequences. Spatial degradation is synthesized using the RealBasicVSR~\cite{chan2022investigating} pipeline, followed by rescaling to produce videos with consistent content at different spatial scales, while the original videos serve as GT. Unless otherwise specified, we evaluate at spatiotemporal scale $\alpha,\beta=4$ on the synthetic benchmarks UDM10~\cite{yi2019progressive}, SPMCS~\cite{tao2017detail}, and YouHQ40~\cite{zhou2024upscale}, as well as the real-world benchmarks VideoLQ~\cite{chan2022investigating} and MovieLQ~\cite{yu2026sparkvsr}. To assess continuous reconstruction, we use GoPro~\cite{nah2017deep}, a benchmark widely used in C-STVSR~\cite{chen2022videoinr,chen2023motif,kim2025bf}, at scales both within and outside the training distribution. Synthetic evaluation uses the same degradation pipeline as in training. 

\begin{figure*}[t]
    \centering
    \includegraphics[
        width=\linewidth,
        pagebox=cropbox
    ]{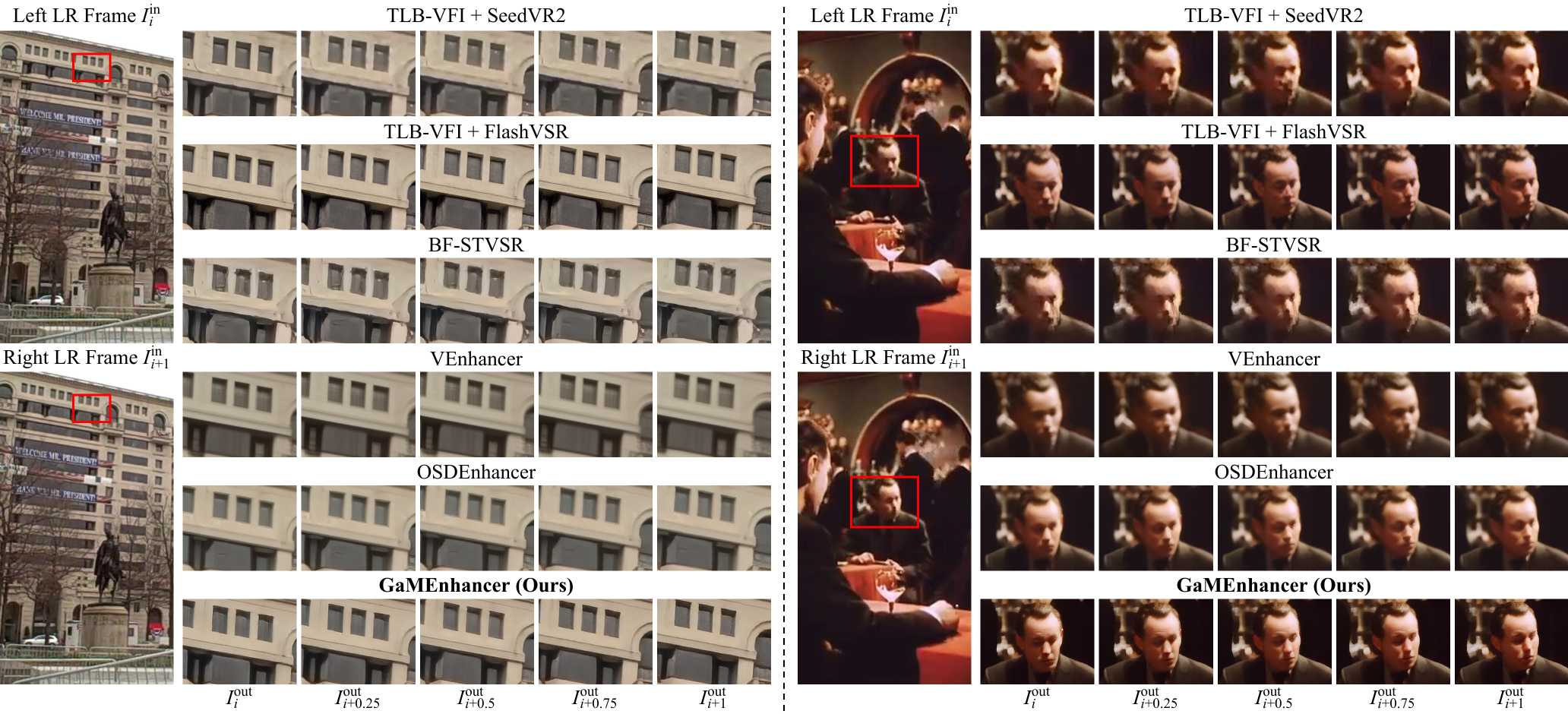}
    \vspace{-0.7cm}
    \caption{Qualitative comparison on real-world videos from VideoLQ~\cite{chan2022investigating} (left) and MovieLQ~\cite{yu2026sparkvsr} (right). Zoom in for the best view.}
    \vspace{-0.5cm}
    \label{fig:qualitative}
\end{figure*}

\noindent\textbf{Implementation Details.}
We use FlashVSR-Tiny~\cite{zhuang2026flashvsr} as our pretrained backbone, whose causal architecture and feature caches naturally support streaming inference. 
To balance representation capacity and computational cost, we set the default canonical densification factors to $\alpha'=4$ and $\beta'=2$. Training uses 17 sparse input frames of size $64\times64$, with spatial scales $\alpha\in[4,8]$ and temporal scales $\beta$ uniformly sampled from $\{4,6,8\}$. For low-frame-rate videos from~\cite{chen2025dove}, we fix $\beta=4$. After adaptation at canonical timestamps, pixel supervision covers canonical frames and one randomly sampled intermediate frame per canonical interval. We use AdamW~\cite{loshchilov2019decoupled} with $\beta_1=0.9$, $\beta_2=0.999$, and weight decay $0.01$, training on four NVIDIA RTX PRO 6000D GPUs with a total batch size of 4. The three stages run for 20,000, 5,000, and 10,000 iterations, respectively. In Stage 1, the diffusion model and input projector are trained at a learning rate of $2\times10^{-5}$ for the first 10,000 iterations, followed by joint training with the TCMM feature bridge and context adapters at $1\times10^{-5}$ for the remaining iterations. Stages 2 and 3 use a learning rate of $5\times10^{-5}$.

\begin{table}[!t]
    \centering
    \caption{Complexity comparison among diffusion-based methods, evaluated on an NVIDIA RTX PRO 6000D by generating a 33-frame video from~\cite{zhou2024upscale} at $1080\times1920$ resolution with $\alpha,\beta=4$. Totals and component values are rounded independently.}
    \vspace{-0.2cm}
    \label{tab:efficiency}
    \begingroup
    \renewcommand{\bestresult}[1]{\textbf{#1}}
    \fontsize{6.5}{7.5}\selectfont
    \setlength{\tabcolsep}{0.5pt}
    \renewcommand{\arraystretch}{1.18}
    \renewcommand{\resultblank}{\phantom{00.0}}
    \begin{tabular*}{\columnwidth}{@{\extracolsep{\fill}}l|lll@{}}
    \hline
Method & Steps$\downarrow$ & Time (s)$\downarrow$ & Params (B)$\downarrow$ \\
    \hline
TLB-VFI~\cite{lyu2025tlb} + SeedVR2~\cite{wang2025seedvr2} & \stepparts{10}{1} & \effparts{63.3}{2.89}{60.4} & \effparts{3.69}{0.05}{3.64} \\
TLB-VFI~\cite{lyu2025tlb} + FlashVSR~\cite{zhuang2026flashvsr} & \stepparts{10}{1} & \effparts{11.8}{2.89}{8.93} & \effparts{1.80}{0.05}{1.75} \\
TLB-VFI~\cite{lyu2025tlb} + Stream-DiffVSR~\cite{shiu2026stream} & \stepparts{10}{4} & \effparts{41.4}{2.89}{38.5} & \effparts{\bestresult{1.07}}{0.05}{1.03} \\
    \hline
LDF-VFI~\cite{peng2026towards} + SeedVR2~\cite{wang2025seedvr2} & \stepparts{16}{1} & \effparts{90.6}{30.1}{60.4} & \effparts{5.45}{1.81}{3.64} \\
LDF-VFI~\cite{peng2026towards} + FlashVSR~\cite{zhuang2026flashvsr} & \stepparts{16}{1} & \effparts{39.1}{30.1}{8.93} & \effparts{3.56}{1.81}{1.75} \\
LDF-VFI~\cite{peng2026towards} + Stream-DiffVSR~\cite{shiu2026stream} & \stepparts{16}{4} & \effparts{68.7}{30.1}{38.5} & \effparts{2.84}{1.81}{1.03} \\
    \hline
VEnhancer~\cite{he2024venhancer} & 15 & 353\phantom{.} & 2.50 \\
OSDEnhancer~\cite{wei2026taming} & \bestresult{1} & 76.3 & 6.42 \\
    \hline
\textbf{GaMEnhancer (Ours)} & \bestresult{1} & \bestresult{7.44} & 1.76 \\
    \hline
    \end{tabular*}
    \endgroup
    \vspace{-0.5cm}
\end{table}

\noindent\textbf{Evaluation Metrics.}
To evaluate our method, we employ comprehensive metrics: PSNR and SSIM~\cite{wang2004image} for reconstruction fidelity, LPIPS~\cite{zhang2018unreasonable} for perceptual similarity, FloLPIPS~\cite{danier2022flolpips} for temporal perceptual quality, CLIP-IQA~\cite{wang2023exploring} and MANIQA~\cite{yang2022maniqa} for no-reference image quality, and FasterVQA~\cite{wu2023neighbourhood} and DOVER~\cite{wu2023exploring} for no-reference video quality. On the real-world benchmarks~\cite{chan2022investigating,yu2026sparkvsr} without GT, we report only the no-reference metrics. For continuous-scale evaluation, we adopt LPIPS and FloLPIPS, following common practice in generative methods~\cite{zhang2025eden,xue2026single}.

\subsection{Comparison with State-of-the-Art Methods}
\label{sec:ComparisonwithSOTAMethods}
We compare GaMEnhancer with the state-of-the-art methods for STVSR: 1) cascaded efficient diffusion-based VFI and VSR methods, combining TLB-VFI~\cite{lyu2025tlb} or LDF-VFI~\cite{peng2026towards} with SeedVR2~\cite{wang2025seedvr2}, FlashVSR~\cite{zhuang2026flashvsr}, or Stream-DiffVSR~\cite{shiu2026stream}; 2) unified conventional STVSR methods, including VideoINR~\cite{chen2022videoinr}, MoTIF~\cite{chen2023motif}, BF-STVSR~\cite{kim2025bf}, STNO~\cite{zhang2025space}, and V$^{3}$~\cite{becker2025continuous}; and 3) unified diffusion-based STVSR methods, including VEnhancer~\cite{he2024venhancer} and OSDEnhancer~\cite{wei2026taming}. For a fair comparison, we evaluate the unified conventional STVSR models trained on the same datasets and degradation settings as ours.

\begin{figure}[t]
    \centering
    \includegraphics[
        width=\columnwidth,
        pagebox=cropbox
    ]{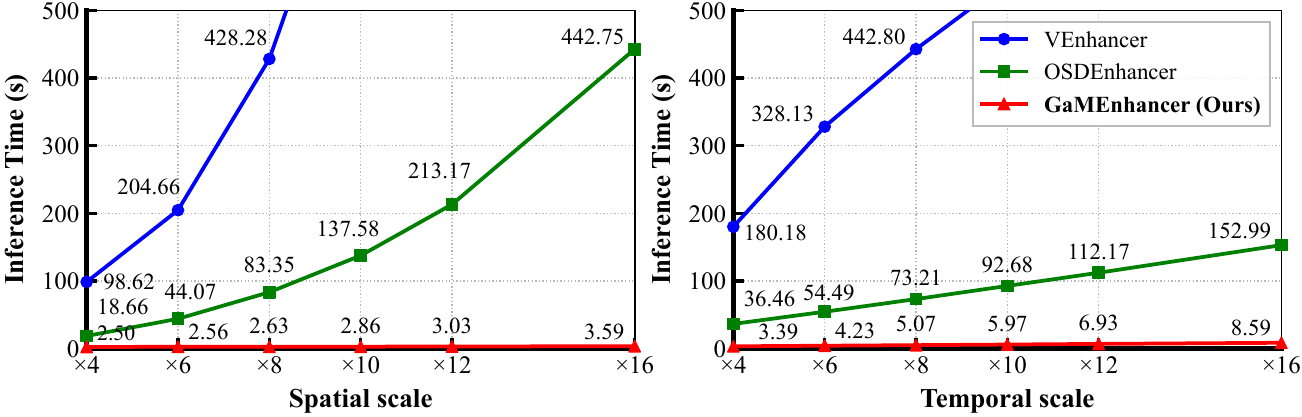}
    \vspace{-0.8cm}
    \caption{Inference time across spatial scales (fixed $\beta=2$) and temporal scales (fixed $\alpha=4$), using the 9-frame $256\times256$ inputs.}
    \vspace{-0.6cm}
    \label{fig:scale_cost}
\end{figure}

\begin{table*}[t]
    \centering
    \caption{Ablations on content-adaptive Gaussian modeling. \# Gaussians (K) / Frame reports the average Gaussian count per frame, and Time (ms) / Frame reports the per-frame runtime of decoder branches and Gaussian rasterization on an NVIDIA RTX PRO 6000D.}
    \vspace{-0.2cm}
    \label{tab:ablation}
    \begingroup
    \scriptsize
    \renewcommand{\arraystretch}{1.12}
    \newcommand{\ablationrows}{%
        \hline
        Method & Allocation & Directional Offset & Covariance Bank & Residual Color
        & \mbox{CLIP-IQA$\uparrow$} & \mbox{MANIQA$\uparrow$} & \mbox{DOVER$\uparrow$}
        & \mbox{\# Gaussians (K) / Frame} & \mbox{Time (ms) / Frame} \\
        \hline
        (a) & Fixed & $\checkmark$ & $\times$ & $\checkmark$ & 0.495 & 0.344 & 0.561 & 11059 & 104.71 \\
        (b) & Hierarchical & $\checkmark$ & $\times$ & $\checkmark$ & 0.502 & 0.343 & 0.558 & 6184 & 85.85 \\
        (c) & Four-quadrant & $\times$ & $\times$ & $\checkmark$ & 0.504 & 0.339 & 0.561 & 4071 & 82.44 \\
        (d) & Four-quadrant & $\checkmark$ & $\checkmark$ & $\checkmark$ & 0.460 & 0.342 & 0.559 & 4071 & 82.44 \\
        (e) & Four-quadrant & $\checkmark$ & $\times$ & $\times$ & 0.458 & 0.317 & 0.551 & 4071 & 82.44 \\
        \rowcolor{gray!15}
        Full model & Four-quadrant & $\checkmark$ & $\times$ & $\checkmark$ & \textbf{0.515} & \textbf{0.345} & \textbf{0.563} & \textbf{4071} & \textbf{82.44} \\
        \hline
    }
    \setlength{\tabcolsep}{4pt}
    \sbox0{\begin{tabular}{c|cccc|ccccc}\ablationrows\end{tabular}}
    \ifdim\wd0>\textwidth
        \resizebox{\textwidth}{!}{\usebox0}
    \else
        \setlength{\tabcolsep}{\dimexpr\tabcolsep+(\textwidth-\wd0)/20\relax}
        \begin{tabular}{c|cccc|ccccc}
            \ablationrows
        \end{tabular}
    \fi
    \endgroup
    \vspace{-0.5cm}
\end{table*}

\noindent\textbf{Quantitative Comparison.} Table~\ref{tab:main_results} shows that GaMEnhancer achieves the best LPIPS and FloLPIPS across all benchmarks with GT, indicating superior perceptual and temporal quality while maintaining competitive fidelity. Compared with cascades that combine our pretrained backbone~\cite{zhuang2026flashvsr} with TLB-VFI~\cite{lyu2025tlb} or LDF-VFI~\cite{peng2026towards}, GaMEnhancer delivers broad gains in fidelity and perceptual quality, highlighting the benefits of joint spatiotemporal modeling. Our method also surpasses recent OSDEnhancer~\cite{wei2026taming} across all quality metrics on real-world benchmarks, demonstrating superior robustness under complex degradations. Table~\ref{tab:gopro_results} further demonstrates our effectiveness for C-STVSR. GaMEnhancer outperforms all conventional methods at every scale and diffusion-based methods in most settings, including spatiotemporal scales beyond the training ranges (e.g., $\alpha,\beta=12$). These results demonstrate strong generalization across datasets and scales, supporting Gaussian modeling as a scalable alternative to redundant generation on dense output grids.

\noindent\textbf{Qualitative Comparison.} Figure~\ref{fig:qualitative} presents visual comparisons of real-world videos. Conventional methods such as BF-STVSR~\cite{kim2025bf} struggle to recover fine details, while cascaded methods~\cite{lyu2025tlb,wang2025seedvr2,zhuang2026flashvsr} exhibit blur and structural distortions consistent with error accumulation across stages. Compared to diffusion-based methods~\cite{he2024venhancer,wei2026taming}, GaMEnhancer produces temporally consistent reconstructions with sharper building structures and more natural faces, further demonstrating the effectiveness of integrating content-adaptive Gaussian modeling into the diffusion framework. 

\noindent\textbf{Computational Efficiency.} As shown in Table~\ref{tab:efficiency}, GaMEnhancer achieves the fastest inference with a competitive parameter count. It provides over $47\times$ acceleration over VEnhancer~\cite{he2024venhancer} and uses $16.7\%$ less time than FlashVSR~\cite{zhuang2026flashvsr} alone while further achieving temporal interpolation. On the same device, Figure~\ref{fig:scale_cost} shows that previous diffusion-based STVSR methods~\cite{he2024venhancer,wei2026taming} exhibit nonlinear runtime growth with spatial scale and steep growth with temporal scale. In contrast, GaMEnhancer requires only $1.44\times$ and $2.53\times$ the runtime for fourfold increases in spatial and temporal scales, respectively, since diffusion cost remains fixed and additional computation is confined to lightweight Gaussian decoding and rasterization.

\begin{figure}[t]
    \centering
    \vspace{-0.1cm}
    \includegraphics[
        width=\columnwidth,
        pagebox=cropbox
    ]{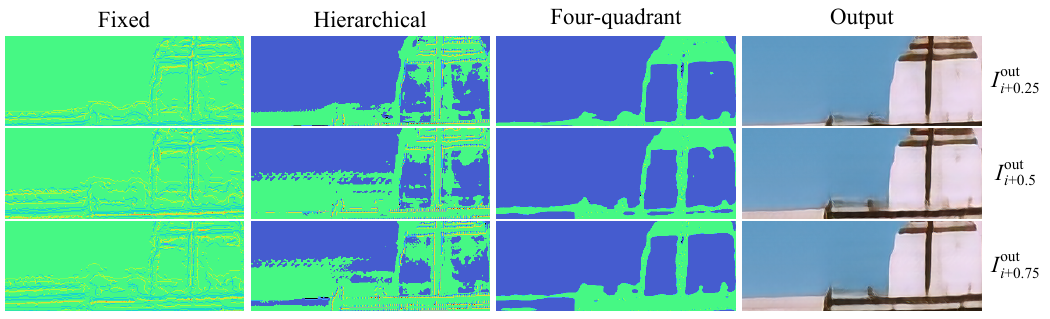}
    \vspace{-0.6cm}
    \caption{Visual ablations of Gaussian allocation across three consecutive interpolated frames.}
    \vspace{-0.6cm}
    \label{fig:capacity_ablation}
\end{figure}

\subsection{Ablation Study}
\label{sec:AblationStudy}
To assess the effectiveness of our proposed method, we train all variants using the same protocol as the main experiments. Table~\ref{tab:ablation} examines the quality and efficiency of content-adaptive Gaussian modeling on a real-world benchmark~\cite{yu2026sparkvsr} using the final pipeline outputs. Table~\ref{tab:tcmm_ablation} evaluates all frames reconstructed by the native RGB head on a synthetic benchmark~\cite{yi2019progressive} to assess the accuracy of the shared features supplied by TCMM to the Gaussian branches.

\noindent\textbf{Four-Quadrant Allocation \& Directional Offsets.} In Table~\ref{tab:ablation}, switching from fixed-density allocation~\cite{chen2025generalized,peng2026pixel,shi2026gs} with four Gaussians per canonical grid anchor (a) to successive hierarchical expansion~\cite{federico2026learning} (b) reduces the Gaussian count but slightly lowers MANIQA and DOVER. Our four-quadrant mechanism selects directional slots in parallel, leading on all quality metrics with $63.2\%$ fewer Gaussians and $21.3\%$ less Gaussian processing time per frame than (a). As shown in Figure~\ref{fig:capacity_ablation}, where Gaussian density increases from blue through green and yellow to red, our slot selection adapts local capacity more flexibly than hierarchical splitting with fixed densification factors, using a lower Gaussian density in smooth regions to reduce redundancy and a higher density around complex structures to capture fine details. Variant (c) removes explicit directionality from the offsets in the full model and performs worse across all quality metrics at the same Gaussian count and processing time, indicating the benefit of content-adaptive center placement within assigned quadrants.

\noindent\textbf{Covariance Parameterization \& Residual Color.} Replacing our log-symmetric parameterization with weighting over a fixed covariance bank (d)~\cite{peng2026pixel} lowers all quality metrics in Table~\ref{tab:ablation}, particularly CLIP-IQA, suggesting that predefined covariance mixtures limit geometric flexibility for detail synthesis. The full model also outperforms direct color prediction (e) across all metrics, which demonstrates the benefit of using the native RGB output as a color prior and learning residual corrections for Gaussian modeling.

\begin{table}[t]
    \centering
    \caption{Ablations on TCMM in the Gaussian decoder.}
    \vspace{-0.2cm}
    \label{tab:tcmm_ablation}
    \begingroup
    \scriptsize
    \renewcommand{\arraystretch}{1.12}
    \newcommand{\tcmmrows}{%
        \hline
        Variant & PSNR$\uparrow$ & LPIPS$\downarrow$ & FloLPIPS$\downarrow$ \\
        \hline
        Flow from degraded inputs & 25.30 & 0.247 & 0.269 \\
        Context-free TCMM & 25.35 & 0.245 & 0.261 \\
        Fully trainable TCMM & 25.14 & 0.246 & 0.266 \\
        \rowcolor{gray!15}
        Full TCMM & \textbf{25.39} & \textbf{0.243} & \textbf{0.261} \\
        \hline
    }
    \sbox0{FloLPIPS$\downarrow$}
    \edef\tcmmmetricwidth{\the\wd0}
    \setlength{\tabcolsep}{0pt}
    \sbox0{\begin{tabular}{l|*{3}{C{\tcmmmetricwidth}}}\tcmmrows\end{tabular}}
    \setlength{\tabcolsep}{\dimexpr(\columnwidth-\wd0)/8\relax}
    \begin{tabular}{l|*{3}{C{\tcmmmetricwidth}}}
        \tcmmrows
    \end{tabular}
    \endgroup
    \vspace{-0.5cm}
\end{table}

\noindent\textbf{Time-Conditioned Motion Module.} Direct flow estimation from degraded inputs with linear interpolation, as in prior work~\cite{shi2026gs}, worsens all metrics in Table~\ref{tab:tcmm_ablation}, suggesting less reliable alignment under complex degradations. Our TCMM combines reliable diffusion synthesis on a denser temporal grid with query-time conditioning to better align neighboring features. Removing native multiscale context degrades PSNR and LPIPS, supporting its role in supplementing the limited information in neighboring features. Fully trainable TCMM also underperforms across all metrics, validating our strategy of freezing pretrained motion estimation blocks while training the essential adapters. 

\section{Conclusion}
\label{Conclusion}
In this paper, we present GaMEnhancer, a diffusion framework for efficient C-STVSR that decodes shared latents into content-adaptive Gaussians, decoupling diffusion inference from output spatiotemporal resolution. Our four-quadrant construction adapts capacity and placement to content, while log-symmetric covariance modeling preserves geometric flexibility. The Gaussian decoder uses TCMM with native context and query-time conditioning for coherent reconstruction. Experiments demonstrate its effectiveness, efficiency, and generalization across datasets and scales, supporting Gaussian modeling as a scalable alternative to redundant generation on dense output grids.

{
    \small
    \bibliographystyle{ieeenat_fullname}
    \bibliography{main}
}

\clearpage
\maketitlesupplementary
\appendix
\setcounter{equation}{0}
\setcounter{figure}{0}
\setcounter{table}{0}
\setcounter{algorithm}{0}
\renewcommand{\theequation}{\roman{equation}}
\renewcommand{\thefigure}{\roman{figure}}
\renewcommand{\thetable}{\roman{table}}
\renewcommand{\thealgorithm}{\roman{algorithm}}
\renewcommand{\theHequation}{supp.\arabic{equation}}
\renewcommand{\theHfigure}{supp.\arabic{figure}}
\renewcommand{\theHtable}{supp.\arabic{table}}
\def\theHalgorithm{supp.\arabic{algorithm}}

This supplementary material is organized as follows:
\begin{itemize}
    \item Details of the network architecture (Sec.~\ref{sec:supp_implementation}).
    \item Detailed workflow of the proposed Gaussian decoding algorithm (Sec.~\ref{sec:supp_algorithm}).
    \item Theoretical and experimental analysis of our proposed log-symmetric covariance parameterization (Sec.~\ref{sec:supp_covariance}).
    \item Further ablation studies on continuous STVSR strategies, Gaussian attribute construction, and canonical grid densification (Sec.~\ref{sec:supp_ablation}).
    \item Temporal consistency comparisons with existing state-of-the-art methods (Sec.~\ref{sec:supp_temporal}).
    \item More qualitative results across datasets, scales, and methods, along with Gaussian visualizations (Sec.~\ref{sec:supp_qualitative}).
\end{itemize}

\section{Architecture Details}
\label{sec:supp_implementation}
For the network architecture, we detail the TCMM and the two branches of the Gaussian decoder. The TCMM feature bridge first applies a $3\times3$ convolution with SiLU, followed by a residual block containing two $3\times3$ convolutions separated by SiLU. The resulting features pass through two parallel $3\times3$ convolutional heads, each followed by pixel shuffle, whose outputs serve as the image and feature inputs to the pretrained motion estimation blocks~\cite{huang2022real}, respectively. Each context adapter projects the decoder features with a $1\times1$ convolution and concatenates the aligned endpoint features with the flows, mask logits, and spatially broadcast relative query time. The concatenated inputs pass through a $3\times3$ convolution, SiLU, and a $1\times1$ convolution to produce a context correction. In the corresponding motion estimation block, the context correction is added to the features aggregated by the first $3\times3$ convolutional layer and its activation before they pass through the second $3\times3$ convolutional layer. Each branch starts with a $3\times3$ convolution and SiLU, followed by a residual block whose residual path applies RMSNorm~\cite{zhang2019root} and two $3\times3$ convolutions separated by SiLU. The slot activation branch ends with a $3\times3$ convolution and sigmoid, while the attribute prediction branch uses three independent heads, each consisting of two $3\times3$ convolutions separated by SiLU, to predict offsets, covariance parameters, and RGB residuals.

\section{Gaussian Decoding Algorithm}
\label{sec:supp_algorithm}

Algorithm~\ref{alg:gaussian_decoder} details how the proposed Gaussian decoder converts restored diffusion latents into frames at the requested spatial and temporal scales. The workflow covers shared canonical feature extraction, motion alignment at query timestamps, slot activation, Gaussian attribute prediction, and final rasterization.

\begin{algorithm}[t]
\caption{Gaussian Decoding Workflow}
\label{alg:gaussian_decoder}
\scriptsize
\begin{algorithmic}[1]
\Require Latents $\hat{\mathbf{z}}$, spatial scale $\alpha$, query timestamps $\{\tau_j\}_{j=0}^{\beta}$ according to temporal scale $\beta$
\Ensure Output frames $\{I_{\tau_j}^{\mathrm{out}}\}_{j=0}^{\beta}$

\State Decode $\hat{\mathbf{z}}$ into $\{\hat{F}_{\tau_{j'}}\}_{j'=0}^{\beta'}$.
\State Extract native multiscale context and run the feature bridge.

\For{each query timestamp $\tau_j$}
    \If{$\tau_j$ matches a canonical timestamp $\tau_{j'}$}
        \State $\hat{F}_{\tau_j}\gets\hat{F}_{\tau_{j'}}$.
    \Else
        \State Find canonical neighbors $\tau_{j'}$ and $\tau_{j'+1}$.
        \State $\eta_j\gets
               \frac{\tau_j-\tau_{j'}}{\tau_{j'+1}-\tau_{j'}}$.
        \State Query TCMM at $\eta_j$ to obtain $\hat{F}_{\tau_j}$.
    \EndIf

    \State Feed $\hat{F}_{\tau_j}$ into the two branches.
    \State Activate slots per anchor and obtain offset, covariance and color fields.

    \For{each active slot $(a,q)$ defining primitive $G_n$}
        \State Obtain $d_{a,q}$ from the offset field and compute $\mu_n$ via Eq.~\eqref{eq:quadrant_center}.
        \State Sample the covariance field at $\mu_n$ and construct $\Sigma_n$ using Eq.~\eqref{eq:log_covariance}.
        \State Sample the dense color field at $\mu_n$
               to obtain $\gamma_n$.
    \EndFor

    \State Transform $\mu_n,\Sigma_n$ to output coordinates at $\alpha$.
    \State Rasterize $\{G_n\}_{n=1}^{N}$ to obtain $I_{\tau_j}^{\mathrm{out}}$.
\EndFor
\end{algorithmic}
\end{algorithm}

\section{Analysis of Covariance Parameterization}
\label{sec:supp_covariance}

We prove that the covariance construction in Eq.~\eqref{eq:log_covariance} yields a symmetric positive definite matrix for every Gaussian primitive. By construction, $L_n$ is real and symmetric. It therefore admits the eigendecomposition
\begin{equation}
L_n=V_n\operatorname{diag}(\nu_{1,n},\nu_{2,n})V_n^\top,
\label{eq:supp_log_eigendecomposition}
\end{equation}
where $V_n$ is orthogonal and $\nu_{1,n},\nu_{2,n}\in\mathbb{R}$. Applying the matrix exponential and adding the isotropic term gives
\begin{equation}
\Sigma_n
=V_n\operatorname{diag}
\bigl(e^{\nu_{1,n}}+\epsilon,e^{\nu_{2,n}}+\epsilon\bigr)V_n^\top.
\label{eq:supp_covariance_spd}
\end{equation}
This expression satisfies $\Sigma_n^\top=\Sigma_n$. Since $\epsilon>0$, its eigenvalues $\omega_{1,n}$ and $\omega_{2,n}$ satisfy
\begin{equation}
\begin{aligned}
\omega_{1,n}&=e^{\nu_{1,n}}+\epsilon>\epsilon>0,\\
\omega_{2,n}&=e^{\nu_{2,n}}+\epsilon>\epsilon>0.
\end{aligned}
\label{eq:supp_covariance_eigenvalues}
\end{equation}
Thus, $\Sigma_n$ is symmetric positive definite, satisfying Eq.~\eqref{eq:covariance_structure}.

\begin{figure}[t]
    \centering
    \includegraphics[width=\linewidth]{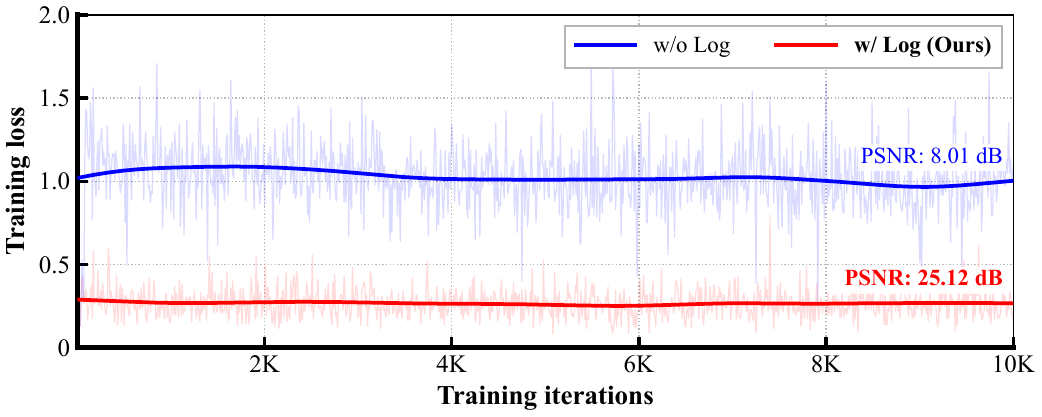}
    \caption{Training loss with and without the log-symmetric covariance parameterization. The annotated PSNR is evaluated on~\cite{yi2019progressive}.}
    \label{fig:supp_covariance_training}
\end{figure}

We further evaluate the effect of our bounded log-symmetric parameterization on training stability and reconstruction quality. As shown in Figure~\ref{fig:supp_covariance_training}, the variant without this parameterization fails to converge stably, with larger loss fluctuations and persistently higher training loss, resulting in a validation PSNR of only 8.01 dB. Instead, our formulation yields lower training loss with smaller fluctuations and achieves 25.12 dB, supporting its effectiveness in stabilizing Gaussian modeling and reconstruction quality.

\begin{table}[t]
    \centering
    \caption{Ablations on continuous STVSR strategies.}
    \label{tab:strategy_ablation}
    \begingroup
    \scriptsize
    \renewcommand{\arraystretch}{1.12}
    \newcommand{\strategyrows}{%
        \hline
        Strategy
        & CLIP-IQA$\uparrow$
        & MANIQA$\uparrow$
        & DOVER$\uparrow$ \\
        \hline
        Pre-upsampling
        & 0.481 & 0.324 & 0.564 \\
        Point-wise INR
        & 0.501 & 0.315 & 0.521 \\
        \rowcolor{gray!15}
        Adaptive Gaussian
        & 0.515 & 0.345 & 0.563 \\
        \hline
    }
    \setlength{\tabcolsep}{0pt}
    \sbox0{\begin{tabular}{l|ccc}\strategyrows\end{tabular}}
    \setlength{\tabcolsep}{\dimexpr(\columnwidth-\wd0)/8\relax}
    \begin{tabular}{l|ccc}
        \strategyrows
    \end{tabular}
    \endgroup
\end{table}

\section{Further Ablation Studies}
\label{sec:supp_ablation}

Following the evaluation protocol in Table~\ref{tab:ablation}, we conduct further ablation studies on continuous STVSR strategies, Gaussian attribute construction, and canonical grid densification. All inference times are measured on an NVIDIA RTX PRO 6000D.

\begin{figure}[t]
    \centering
    \includegraphics[
        width=\columnwidth,
        pagebox=cropbox
    ]{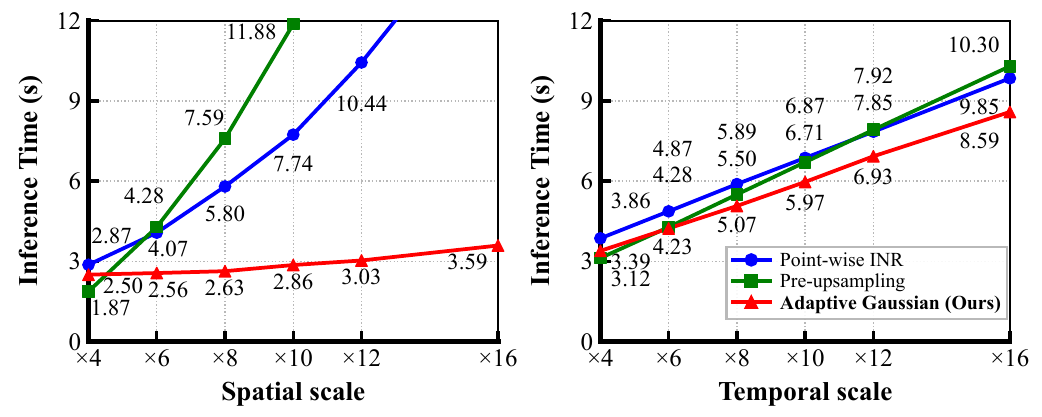}
    \caption{Inference time of continuous STVSR strategies across spatial scales (fixed $\beta=2$) and temporal scales (fixed $\alpha=4$), using the 9-frame $256\times256$ inputs.}
    \label{fig:supp_strategy_scaling}
\end{figure}

\noindent\textbf{Continuous STVSR Strategies.}
In Table~\ref{tab:strategy_ablation}, we construct two variants by replacing our strategy with either pre-upsampling~\cite{wei2026taming} to the target grid before diffusion or point-wise INR decoding~\cite{chen2022videoinr} of diffusion latents. Adaptive Gaussian splatting outperforms point-wise INR decoding on all three quality metrics, indicating a more effective reconstruction from diffusion latents. Compared with pre-upsampling, it also improves CLIP-IQA and MANIQA with comparable DOVER. Figure~\ref{fig:supp_strategy_scaling} shows that our method exhibits modest runtime growth with spatial scale and remains efficient at higher temporal scales. At $\alpha=10$, adaptive Gaussian splatting achieves $2.71\times$ and $4.15\times$ speedups over point-wise INR and pre-upsampling, respectively. At $\beta=16$, the corresponding runtime reductions are $12.8\%$ and $16.6\%$. By keeping diffusion on a fixed canonical grid and handling output scaling through Gaussian decoding and rasterization, our method offers an efficient alternative to dense target-grid diffusion.

\noindent\textbf{Gaussian Attribute Construction.}
In Table~\ref{tab:attribute_ablation}, we replace dense field sampling with a common practice~\cite{chen2025generalized,zeng2025instant} that queries attributes individually for each Gaussian using MLPs. Compared with this variant, dense field sampling reduces per-frame runtime by $35.2\%$ with the same renderer, as point-wise neural queries incur computational overhead similar to that of INR decoding. Overall, dense field sampling enables efficient attribute construction while maintaining comparable reconstruction performance.

\begin{table}[t]
    \centering
    \caption{Ablations on Gaussian attribute construction. Time (ms) reports the average per-frame runtime of the full pipeline.}
    \label{tab:attribute_ablation}
    \begingroup
    \scriptsize
    \renewcommand{\arraystretch}{1.12}
    \newcommand{\attributerows}{%
        \hline
        Variant
        & CLIP-IQA$\uparrow$
        & MANIQA$\uparrow$
        & DOVER$\uparrow$
        & \mbox{Time (ms)$\downarrow$} \\
        \hline
        Point-wise queries
        & 0.527 & 0.344 & 0.565 & 401.64 \\
        \rowcolor{gray!15}
        Dense field sampling
        & 0.515 & 0.345 & 0.563 & 260.11 \\
        \hline
    }
    \setlength{\tabcolsep}{0pt}
    \sbox0{\begin{tabular}{l|cccc}\attributerows\end{tabular}}
    \setlength{\tabcolsep}{\dimexpr(\columnwidth-\wd0)/10\relax}
    \begin{tabular}{l|cccc}
        \attributerows
    \end{tabular}
    \endgroup
\end{table}

\begin{table}[t]
    \centering
    \caption{Ablations on canonical grid densification. Time (ms) reports the average per-frame runtime of the full pipeline.}
    \label{tab:grid_ablation}
    \begingroup
    \scriptsize
    \renewcommand{\arraystretch}{1.12}
    \newcommand{\gridrows}{%
        \hline
        Spatial Factor & Temporal Factor
        & CLIP-IQA$\uparrow$
        & MANIQA$\uparrow$
        & DOVER$\uparrow$
        & \mbox{Time (ms)$\downarrow$} \\
        \hline
        $\alpha'=1$ & $\beta'=1$
        & 0.441 & 0.274 & 0.478 & 43.84 \\
        $\alpha'=6$ & $\beta'=4$
        & 0.328 & 0.299 & 0.508 & 5488.41 \\
        \rowcolor{gray!15}
        $\alpha'=4$ & $\beta'=2$
        & 0.515 & 0.345 & 0.563 & 260.11 \\
        \hline
    }
    \setlength{\tabcolsep}{0pt}
    \sbox0{\begin{tabular}{cc|cccc}\gridrows\end{tabular}}
    \setlength{\tabcolsep}{\dimexpr(\columnwidth-\wd0)/12\relax}
    \begin{tabular}{cc|cccc}
        \gridrows
    \end{tabular}
    \endgroup
\end{table}

\begin{figure*}[!t]
    \centering
    \includegraphics[width=\textwidth]{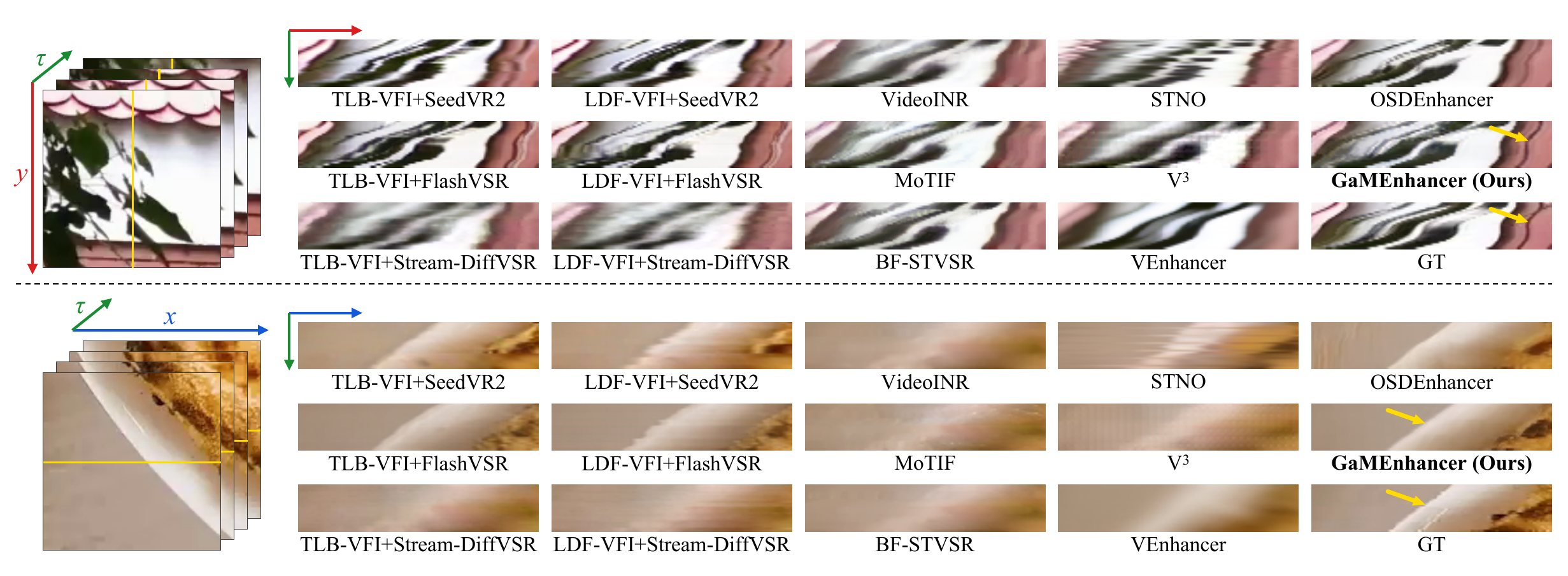}
    \vspace{-0.6cm}
    \caption{Comparison of temporal profiles. We select a column or row (yellow lines) and observe the changes across time.}
    \vspace{-0.4cm}
    \label{fig:temporal_profiles}
\end{figure*}

\noindent\textbf{Canonical Grid Densification.}
Table~\ref{tab:grid_ablation} compares reconstruction quality and efficiency across canonical grids of different densities. Removing canonical densification with $\alpha'=1$ and $\beta'=1$ lowers all three quality metrics, supporting the benefit of increased latent capacity for detail and motion synthesis. Further densification to $\alpha'=6$ and $\beta'=4$ also degrades all three metrics while requiring $21.1\times$ the runtime of our default. Our choice of $\alpha'=4$ and $\beta'=2$ thus achieves a better trade-off between representation capacity and computational cost.

\section{Temporal Consistency Comparisons}
\label{sec:supp_temporal}

In addition to achieving the best overall FloLPIPS performance in Tables~\ref{tab:main_results} and~\ref{tab:gopro_results}, we evaluate temporal consistency using the column and row profiles in Figure~\ref{fig:temporal_profiles}. The profiles reveal uneven boundaries in cascaded diffusion-based methods such as LDF-VFI~\cite{peng2026towards} + FlashVSR~\cite{zhuang2026flashvsr}, as well as temporal banding and blur in unified conventional STVSR methods such as MoTIF~\cite{chen2023motif} and STNO~\cite{zhang2025space}. Also, there are blurred details in VEnhancer~\cite{he2024venhancer} and streak artifacts in OSDEnhancer~\cite{wei2026taming}. In contrast, GaMEnhancer maintains clearer contours and smoother temporal transitions, as observed in its faithful reproduction of the changes in brick textures and the plate edge in GT, validating our superior temporal consistency.

\section{More Qualitative Results}
\label{sec:supp_qualitative}

\begin{figure*}[!t]
    \centering
    \includegraphics[width=\textwidth,height=0.9\textheight,keepaspectratio]{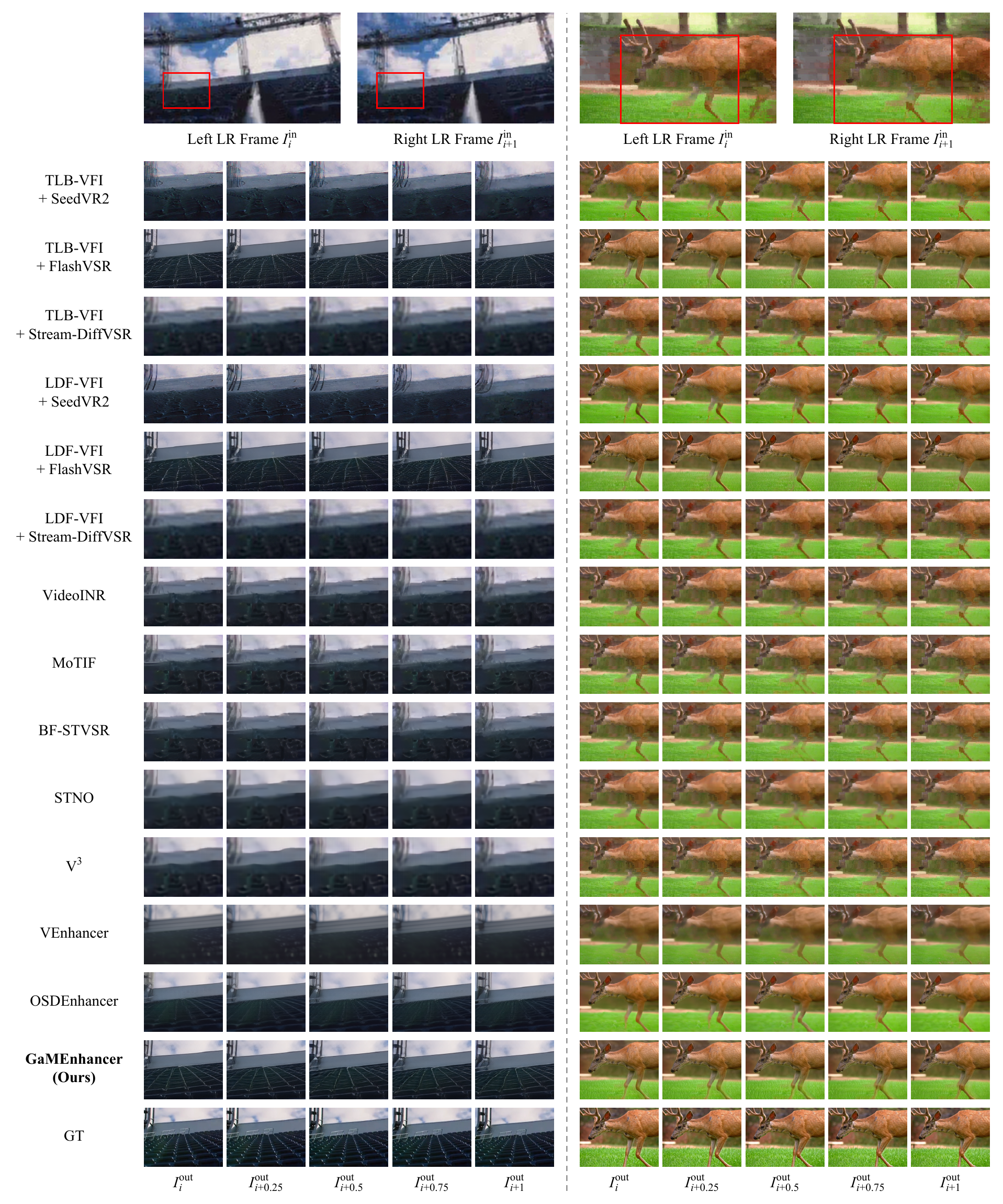}
    \caption{Qualitative comparison on synthetic videos from UDM10~\cite{yi2019progressive} (left) and YouHQ40~\cite{zhou2024upscale} (right). Zoom in for the best view.}
    \label{fig:supp_synthetic}
\end{figure*}

\begin{figure*}[!t]
    \centering
    \includegraphics[width=\textwidth,height=0.9\textheight,keepaspectratio]{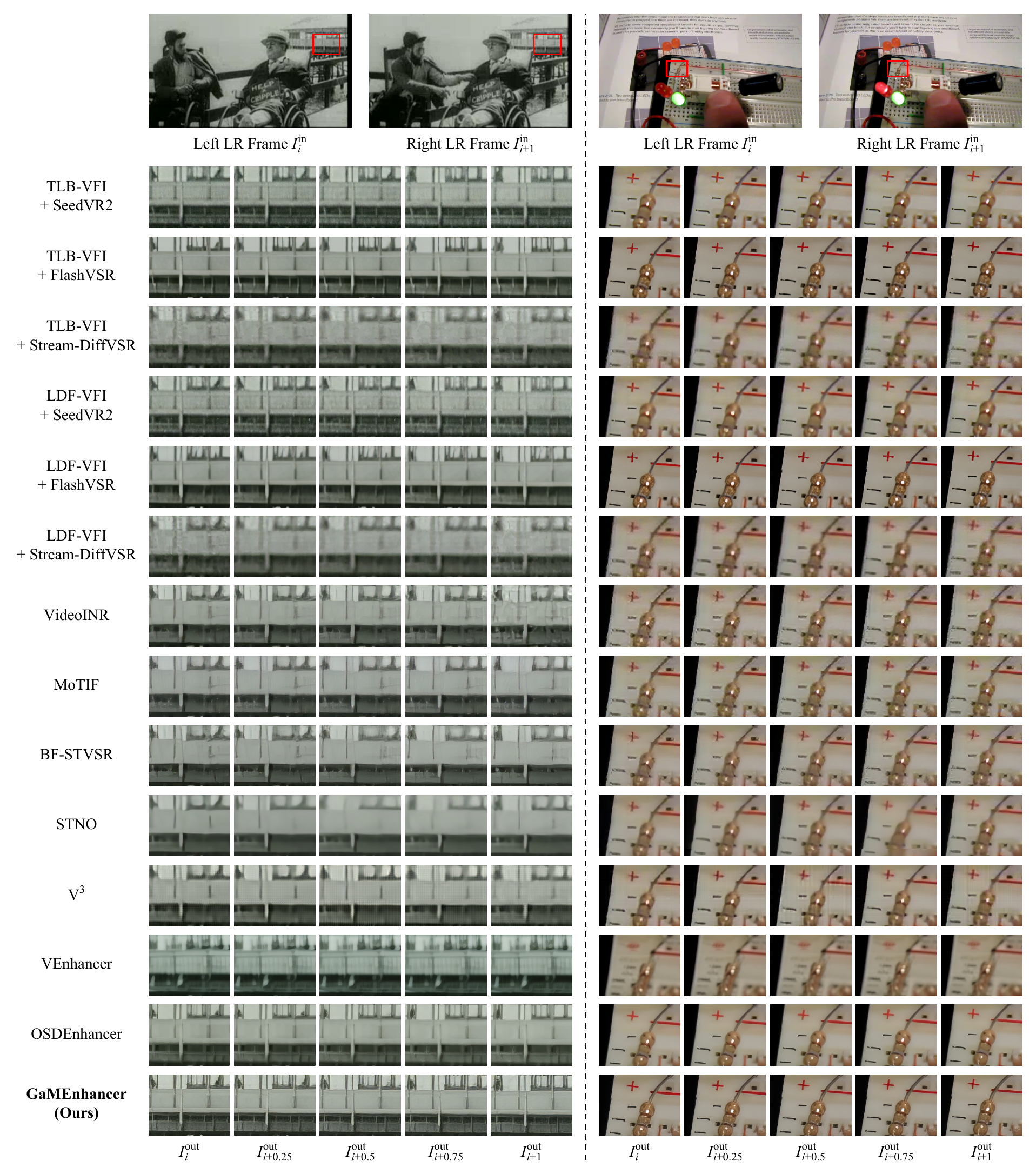}
    \caption{Qualitative comparison on real-world videos from VideoLQ~\cite{chan2022investigating}. Zoom in for the best view.}
    \label{fig:supp_realworld}
\end{figure*}

\begin{figure*}[!t]
    \centering
    \includegraphics[width=\textwidth]{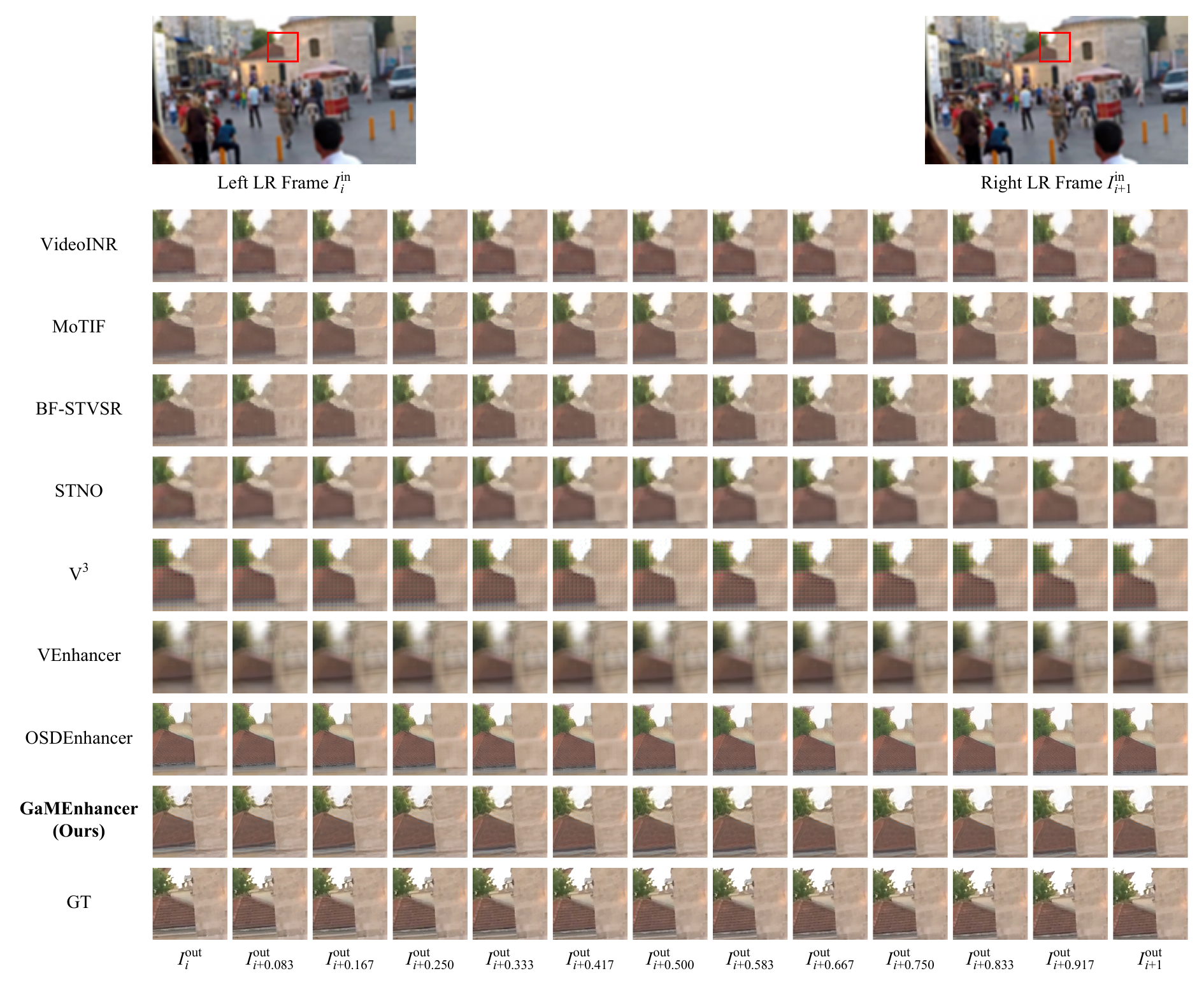}
    \caption{Qualitative comparison on GoPro~\cite{nah2017deep} with spatial scale $\alpha=8$ and temporal scale $\beta=12$. Zoom in for the best view.}
    \label{fig:supp_gopro_scale12}
\end{figure*}

\begin{figure*}[!t]
    \centering
    \includegraphics[width=\textwidth]{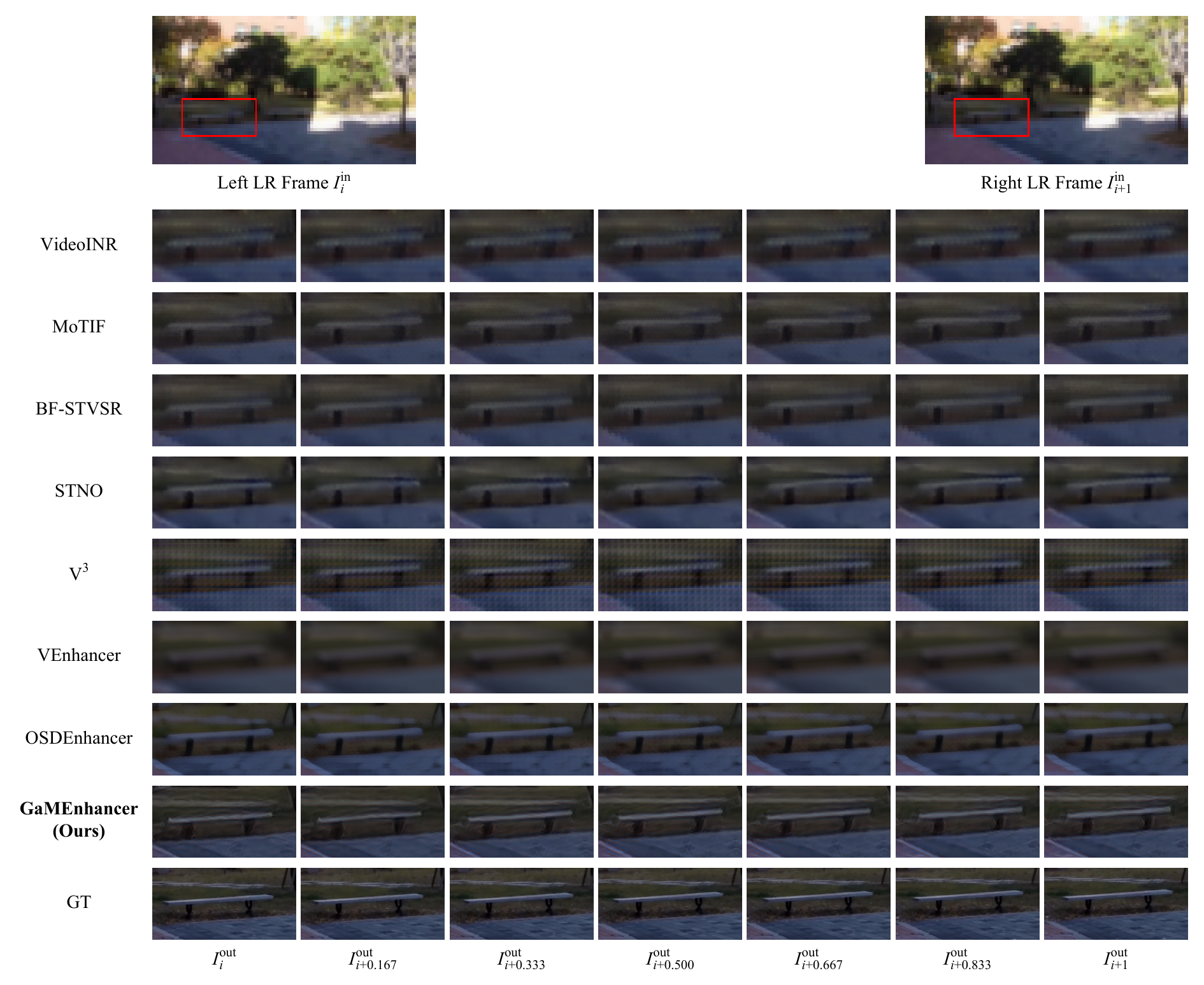}
    \caption{Qualitative comparison on GoPro~\cite{nah2017deep} with spatial scale $\alpha=16$ and temporal scale $\beta=6$. Zoom in for the best view.}
    \label{fig:supp_gopro_scale6}
\end{figure*}

We provide more qualitative results to complement the comparisons in the main paper. Figures~\ref{fig:supp_synthetic} and~\ref{fig:supp_realworld} present additional comparisons with all methods discussed in the main paper on synthetic and real-world videos, respectively. In Figures~\ref{fig:supp_gopro_scale12} and~\ref{fig:supp_gopro_scale6}, we further compare reconstruction quality across highly challenging spatiotemporal scales beyond the training range. These comprehensive results show that GaMEnhancer robustly restores videos with complex degradations and generalizes to out-of-distribution scales, reconstructing finer textures and clearer structures at any time while maintaining spatial fidelity and temporal coherence.

\begin{figure*}[!t]
    \centering
    \vspace{-0.2cm}
    \includegraphics[width=\textwidth]{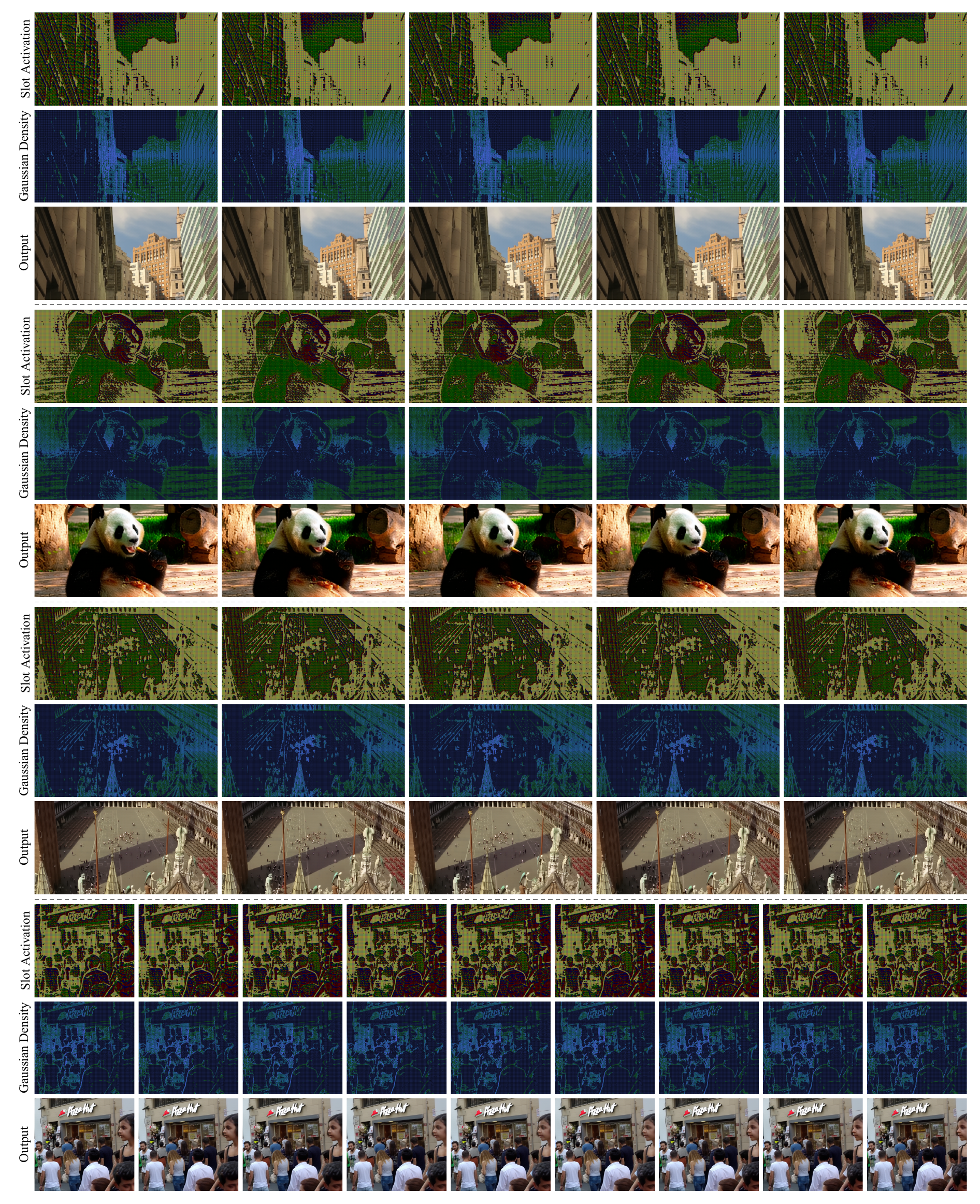}
    \vspace{-0.7cm}
    \caption{Four-quadrant slot activation maps (green, blue, yellow, and red for active upper-left, upper-right, lower-left, and lower-right slots, respectively, and black for inactive slots), Gaussian density maps (warmer colors indicate higher density, with black denoting zero), and reconstruction results on SPMCS~\cite{tao2017detail}, YouHQ40~\cite{zhou2024upscale}, MovieLQ~\cite{yu2026sparkvsr}, and GoPro~\cite{nah2017deep} (top to bottom). Zoom in for the best view.}
    \label{fig:supp_gaussian_density}
\end{figure*}

Furthermore, Figure~\ref{fig:supp_gaussian_density} presents four-quadrant slot activation maps and Gaussian primitive density maps alongside additional reconstruction results. Selective activation of directional slots adapts representation capacity to local content, allocating more primitives to textured regions and fewer to smooth areas. Directional offsets then refine center placement within the assigned quadrants, aligning the resulting primitive distributions more closely with local structures. Across consecutive frames, the slot activation and density maps evolve smoothly with motion, reflecting temporally consistent Gaussian construction. Overall, these results illustrate the effectiveness of our four-quadrant construction for content-adaptive Gaussian modeling.


\clearpage


\end{document}